\documentclass[10pt,twocolumn,letterpaper]{article}

\usepackage[pagenumbers]{cvpr}

\newcommand{\isarxivsinglepdf}{1}

\usepackage{graphicx}
\graphicspath{{Figures/}{figures/}}

\usepackage{colortbl}
\definecolor{bestblue}{RGB}{204,227,247}
\definecolor{secondblue}{RGB}{234,243,252}
\definecolor{oomred}{RGB}{213,218,225}
\definecolor{catgray}{RGB}{242,244,247}
\definecolor{mutedgray}{RGB}{135,142,152}
\newcommand{\gcell}[1]{{\color{mutedgray}#1}}

\usepackage{microtype}

\renewcommand{\paragraph}[1]{\vspace{1mm}\noindent\textbf{#1}}

\newcommand{\bz}{\boldsymbol{z}}   % all tokens of a frame / of all frames
\newcommand{\bs}{\boldsymbol{s}}   % special tokens (camera, registers, priors)
\newcommand{\bx}{\boldsymbol{x}}   % patch tokens
\newcommand{\bg}{\boldsymbol{g}}   % camera
\newcommand{\bt}{\boldsymbol{t}}   % translation
\newcommand{\bq}{\boldsymbol{q}}   % rotation quaternion
\newcommand{\bbf}{\boldsymbol{f}}  % fields of view
\newcommand{\bp}{\boldsymbol{p}}   % 3D point of a patch
\newcommand{\R}{\mathbb{R}}
\DeclareMathOperator{\attn}{attn}

\definecolor{cvprblue}{rgb}{0.21,0.49,0.74}
\usepackage[breaklinks,colorlinks,allcolors=cvprblue]{hyperref}

\def\confName{CVPR}
\def\confYear{2027}

\title{WorldMirror~3: Scalable Feed-Forward 3D Reconstruction with \\ Geometry-Aware Sparse Attention}

\author{%
Pengfei Wang$^{1,2,*}$\hspace{0.75em}Zhenwei Wang$^{2,*}$\hspace{0.75em}Yijia Guo$^{3,2,*}$\hspace{0.75em}Yang Liu$^{4,2,*}$\hspace{0.75em}Hao Yu$^{5,2}$\hspace{0.75em}Junta Wu$^{2}$ \\[0.15em]
Penghao Zhao$^{2}$\hspace{0.75em}Jinhao Zhang$^{2}$\hspace{0.75em}Tengfei Wang$^{2,\dagger \ddagger}$\hspace{0.75em}Lei Zhang$^{1,\ddagger}$\hspace{0.75em}Chunchao Guo$^{2}$ \\[0.45em]
\normalsize $^{1}$The Hong Kong Polytechnic University \quad $^{2}$Tencent Hunyuan \quad $^{3}$Peking University \\[0.05em]
\normalsize $^{4}$NLPR, MAIS, Institute of Automation, Chinese Academy of Sciences \quad $^{5}$Zhejiang University \\[0.35em]
\normalsize \href{https://wang-pengfei.github.io/WorldMirror3_page/}{\textbf{WorldMirror~3 Project Page}}
}

\begin{document}
% Title followed by the full-width teaser (Fig. 1), placed before the abstract
\twocolumn[{%
\renewcommand\twocolumn[1][]{#1}%
\maketitle
\begin{center}
  \centering
  \captionsetup{type=figure}
  \vspace{-1.4em}
  \includegraphics[width=\linewidth]{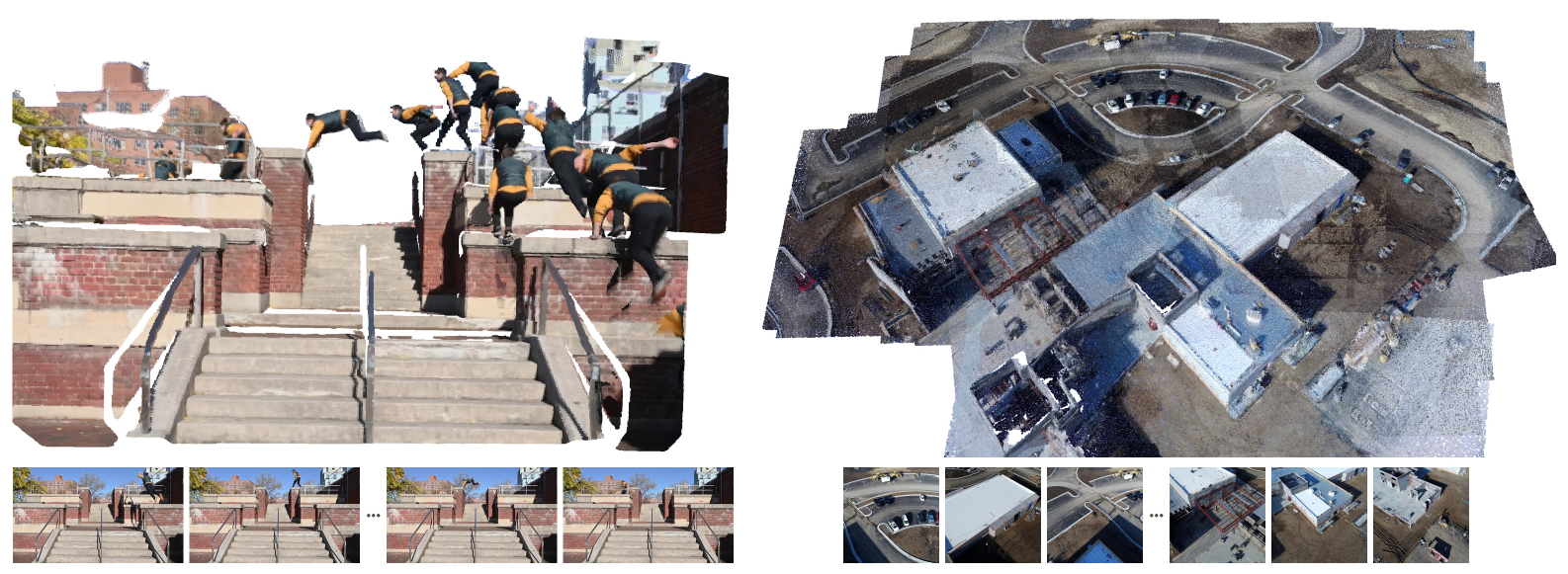}
  \caption{\textbf{Feed-forward 3D reconstruction across dynamic and large-scale scenes.}
  From uncalibrated input views (bottom), WorldMirror~3 estimates cameras and depths in a single pass to reconstruct dense 3D point clouds (top), handling both dynamic human motion (left) and large-scale static aerial scenes (right).}
  \label{fig:teaser}
  \vspace{-0.2em}
\end{center}%
}]

% Flush-left unnumbered author-role & internship footnote on Page 1 (zero hyperref anchor warning)
\makeatletter
\begingroup
\def\@makefntext#1{\noindent #1}%
\begin{NoHyper}%
\footnotetext{%
$^*$Equal contribution.\quad
$^\dagger$Project leader.\quad
$^\ddagger$Corresponding authors.\\
Work done during an internship at Tencent Hunyuan.%
}%
\end{NoHyper}%
\endgroup
\makeatother

\begin{abstract}
Feed-forward reconstruction models such as VGGT perform well on small- and medium-scale scenes but degrade in both accuracy and efficiency on large-scale scenes, largely due to the use of global attention, whose cost grows quadratically with the number of views.
We present \textbf{WorldMirror~3}, a feed-forward model that remains accurate, generalizable, and efficient from small to large scenes with thousands of views.
Our key insight is to allocate attention according to how geometry emerges across network layers.
We use lightweight register attention in early layers where exchanging coarse context suffices, retain global attention in intermediate layers to establish cross-view correspondences, and introduce \emph{geometry-aware sparse attention} in deeper layers: guided by intermediate camera and depth predictions, patch tokens are lifted into a shared 3D space and attend to local 3D neighbors across views, making patch-to-patch attention linear in the number of views.
This design substantially cuts memory and compute without losing accuracy, enabling training with higher-resolution images and more views per scene under the same budget.
We further leverage unlabeled internet videos via asymmetric-context self-distillation for stronger generalization.
WorldMirror~3 achieves state-of-the-art results across static and dynamic scenes, varied resolutions, and zero-shot $360^{\circ}$ panoramas.
On SpatialBench, it reduces large-scale trajectory error by $41.6\%$ and medium-scale depth \mbox{AbsRel} by $50.4\%$ while improving pose $\mathrm{AUC}@30^{\circ}$ by $17.9\%$ over VGGT, and runs $4.5\times$ faster at $600$ frames while scaling to $2{,}000+$ frames on one GPU where VGGT runs out of memory.

\end{abstract}

\section{Introduction}
\label{sec:intro}

Feed-forward multi-view reconstruction models~\cite{wang2025vggt,wang2025pi,depthanything3,liu2025worldmirror,vggtomega2026} jointly estimate camera parameters and dense scene geometry from multiple images in a single forward pass, without requiring per-scene optimization.
Although these models perform well on small- and medium-scale scenes, applications such as large-scale mapping, robot navigation, and digital twin creation often require hundreds or thousands of views.
At this scale, their accuracy degrades markedly and their computational cost becomes prohibitive.

The above-mentioned limitations stem largely from the use of global attention, the main computational bottleneck of current feed-forward models~\cite{wang2025vggt,wang2025pi,depthanything3,keetha2025mapanything,liu2025worldmirror,vggtomega2026}.
These models alternate frame-wise attention within each view with global attention over the tokens of all views; the latter enables cross-view reasoning, but its cost grows quadratically with the number of views.
Beyond inference, this cost also constrains training: under a fixed compute budget, only a limited number of views can be sampled per scene, so models are trained with far fewer views than they need to handle at inference, leading to degradation at scale.
Reducing the cost of global attention is, therefore, the key to both efficient inference and longer-sequence training.

Several methods have sought to reduce this cost.
Training-free methods accelerate pretrained models by merging tokens, attending to subsampled context, or sparsifying attention~\cite{shen2025fastvggt,sun2026avggt,wang2025faster,deng2026saf3r}, but the speedup often comes at the cost of reconstruction quality.
VGGT-$\Omega$~\cite{vggtomega2026} instead modifies the architecture, restricting cross-frame exchange to registers in a quarter of its global layers and saving around $23\%$ of backbone FLOPs; replacing all global layers, however, lowers accuracy, so most dense global layers are retained.
To substantially reduce the cost without sacrificing accuracy, we must determine \emph{which layers actually require dense cross-view attention, and how the remaining layers can exchange information across views more efficiently}.

Our key insight is to allocate attention according to how geometry emerges across network layers.
By probing intermediate representations and cross-view correspondences across layers, we find that 3D geometry unfolds in three stages: coarse context alignment in early layers, correspondence matching in intermediate layers, and progressive refinement of geometric representations in deeper layers, echoing recent observations~\cite{stary2025understandingmultiviewtransformers,bratulic2025geometric,sun2026avggt}.
Based on this insight, we present \textbf{\emph{WorldMirror~3}}, a scalable feed-forward reconstruction model.
In most early layers where exchanging coarse context suffices, it applies lightweight register attention~\cite{darcet2024visiontransformersneedregisters,vggtomega2026} over per-view special tokens (camera, registers, and optional intrinsics/extrinsics priors) and retains dense global attention in intermediate layers where cross-view correspondences are established.
We further find that the camera and depth predicted by intermediate layers are already sufficient to identify which tokens should interact in deeper layers.
We therefore propose \emph{geometry-aware sparse attention} for these layers: predicted geometry lifts patch tokens into a shared 3D space, where Hilbert serialization~\cite{wu2024ptv3} groups spatially nearby tokens across views into fixed-size windows, so each patch token attends to its window tokens and the globally connected special tokens.
Because window size is fixed, patch-to-patch attention in the sparse layers scales linearly with the number of views, leaving only a small quadratic term on special tokens.

At $384\times 512$ with $256$ views, this design cuts $24$-layer backbone training FLOPs by $52\%$ and cross-frame activation memory by $41\%$ relative to dense global attention; paired with a streamlined single-depth DPT head~\cite{ranftl2021vision,vggtomega2026} that removes redundant point-map and tracking heads, WorldMirror~3 reduces whole-model training FLOPs by $53\%$ and GPU memory by $74\%$ compared with VGGT~\cite{wang2025vggt} without sacrificing accuracy.
Under the same compute budget, these savings enable training with higher-resolution images and more views per scene, narrowing the train--test horizon gap.
Beyond labeled data, to broaden scene and motion diversity, we train on unlabeled internet videos via asymmetric-context self-distillation~\cite{huang2026self,zhao2026self}, where a frozen teacher observing dense video frames supervises the student on sparser subsets alongside labeled supervision.
With these designs, a single WorldMirror~3 model accurately reconstructs static and dynamic perspective scenes (\cref{fig:teaser}) as well as zero-shot $360^{\circ}$ panoramas across scales and input resolutions, with or without camera priors.

Our contributions are summarized as follows:
\begin{itemize}
  \item We propose a layer-wise attention design based on how geometry emerges in feed-forward reconstruction models, using register attention in early layers, global attention in intermediate layers, and sparse attention in deeper layers.
  \item We present WorldMirror~3 with geometry-aware sparse attention: in deeper layers, each patch token attends to nearby tokens in 3D guided by intermediate geometry predictions, making patch-to-patch attention linear in the number of views.
  \item We conduct extensive experiments across scene scales, static and dynamic scenes, input resolutions, and zero-shot $360^{\circ}$ panoramas. On SpatialBench~\cite{peng2026spatialbench}, WorldMirror~3 reduces medium-scale depth \mbox{AbsRel} by $50.4\%$ and large-scale trajectory error by $41.6\%$ over VGGT, while running $4.5\times$ faster at $600$ frames and scaling to $2{,}000+$ frames on a single GPU.
\end{itemize}

\section{Related Work}
\label{sec:related}

% Place Figure 2 here (read on Page 2) so LaTeX positions it at the top of Page 3
\begin{figure*}[!t]
  \centering
  \includegraphics[width=0.96\linewidth]{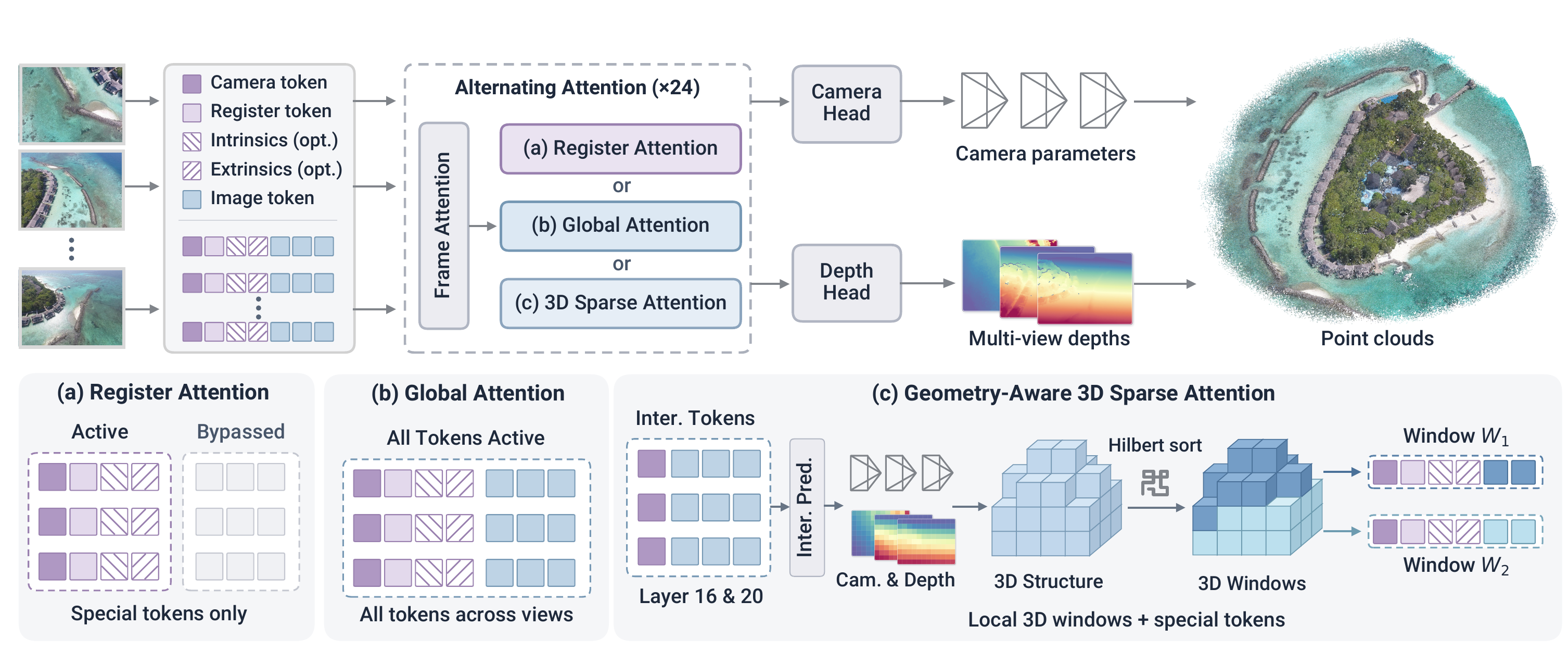}
  \caption{\textbf{Overview of WorldMirror~3.}
  Multi-view images and optional camera priors are tokenized and processed by $24$ alternating-attention blocks to predict cameras, depths, and 3D point clouds.
  Each block pairs frame attention with stage-specific cross-frame attention: \textbf{(a)}~\emph{Register Attention} in early layers, \textbf{(b)}~\emph{Global Attention} in intermediate layers, and \textbf{(c)}~\emph{Geometry-Aware 3D Sparse Attention} over Hilbert-sorted 3D windows and special tokens in deep layers.}
  \label{fig:arch}
\end{figure*}

\noindent\textbf{Feed-Forward Multi-View Reconstruction.}
Moving beyond optimization-based structure-from-motion~\cite{hartley2003multiple,schonberger2016structure} and pairwise pointmap regression requiring post-hoc alignment~\cite{wang2024dust3r,leroy2024grounding}, recent feed-forward models reconstruct multiple views jointly in one pass~\cite{tang2024mv,zhang2025flare,yang2025fast3r}.
VGGT~\cite{wang2025vggt} alternates frame-wise and global attention to predict cameras, dense geometry, and tracks; $\pi^3$~\cite{wang2025pi} removes the reference-view anchor, Depth Anything~3~\cite{depthanything3} adopts a plain transformer backbone, PanoVGGT~\cite{guo2026panovggt} adapts this paradigm to $360^{\circ}$ panoramas, and MapAnything~\cite{keetha2025mapanything}, OmniVGGT~\cite{peng2025omnivggt}, and WorldMirror~\cite{liu2025worldmirror,hy2026hy} incorporate optional camera or geometric priors.
For long sequences, streaming and stateful models compress context into spatial or recurrent memories~\cite{wang24spann3r,wang2025continuous,wu25point3r}, causal KV caches~\cite{zhuo2025streaming,lan2025stream3r,mahdi2025evict3r}, or test-time-training states~\cite{chen2025ttt3r,jin2026zipmap,zhang2026loger}; WorldMirror~3 instead preserves joint all-view reasoning up to thousands of views.
On unlabeled videos, VGGT-$\Omega$~\cite{vggtomega2026} and SelfEvo~\cite{huang2026self} distill from an online EMA teacher under appearance or context asymmetry, whereas we pair a frozen dense-view teacher with labeled anchoring to distill both shared-view geometry and occlusion-aware correspondences.

\vspace{1mm}
\noindent\textbf{Efficient Attention for Multi-View Reconstruction.}
One line of work accelerates individual global layers via token pruning or merging~\cite{shen2025fastvggt,shu2026litevggt,wang2026httm,chen2026come}, frame descriptor compression in FlashVGGT~\cite{wang2026flashvggt}, block-, head-, or dual-branch sparse attention~\cite{wang2025faster,deng2026saf3r,ren2026speed3r}, or sparse linear attention with FP8 quantization in Lite3R~\cite{zhang2026lite3r}.
A second line exploits layer-wise specialization across depth~\cite{stary2025understandingmultiviewtransformers,bratulic2025geometric,han2025emergent}: AVGGT~\cite{sun2026avggt} drops early global layers and subsamples deeper KVs, RegimeVGGT~\cite{you2026regimevggt} adapts merging/downsampling ratios across stages, and VGGT-$\Omega$~\cite{vggtomega2026} trains with register attention in a quarter of global layers.
Unlike these feature-, 2D-, or fixed-pattern schemes, WorldMirror~3 routes deep cross-view interactions via intermediate 3D geometry.

\section{Method}
\label{sec:method}

\Cref{fig:arch} gives an overview of WorldMirror~3, which jointly estimates per-view camera parameters and dense depth maps from multi-view images and optional camera priors.
Instead of applying all-to-all global attention in every block, we align cross-frame attention with the three-stage emergence of 3D geometry across depth: after introducing our token representation and backbone (\cref{sec:method:prelim}), we show in \cref{sec:method:allocation} that early, intermediate, and deep layers specialize in context alignment, correspondence matching, and local refinement, motivating early register attention, intermediate global attention, and deep geometry-aware 3D sparse attention (\cref{sec:method:sparse}).
We then detail our semi-supervised self-distillation (\cref{sec:semi_supervised}) and training objectives (\cref{sec:method:training}).

\subsection{Preliminaries}
\label{sec:method:prelim}

\noindent\textbf{Problem formulation.}
Given $N$ input images $I_1,\dots,I_N$ and optional camera priors, WorldMirror~3 predicts per-view camera parameters $\bg_i=(\bt_i,\bq_i,\bbf_i)\in\R^9$---comprising world-to-camera translation $\bt_i\in\R^3$, rotation quaternion $\bq_i\in\R^4$, and horizontal/vertical fields of view $\bbf_i\in\R^2$---together with a dense depth map $D_i$, which is unprojected with $\bg_i$ to form multi-view 3D point clouds~\cite{vggtomega2026} (\cref{fig:arch}).

\vspace{1mm}
\noindent\textbf{Token representation.}
A DINOv3 ViT~\cite{simeoni2025dinov3} (patch size $16$) encodes each image $I_i$ into $P$ image tokens $\bx_i\in\R^{P\times C}$.
We prepend $M=19$ special tokens $\bs_i\in\R^{M\times C}$ ($M\ll P$)---one camera token, $16$ registers~\cite{darcet2024visiontransformersneedregisters}, and two optional intrinsics and extrinsics prior tokens (replaced by learned null tokens when absent)---forming per-view tokens $\bz_i=(\bs_i,\bx_i)\in\R^{(M+P)\times C}$ and multi-view collections $\bz$, $\bs$, and $\bx$ across all $N$ views.
Following prior findings that stochastic camera-prior conditioning during training accelerates convergence and modestly improves even uncalibrated inference~\cite{keetha2025mapanything,liu2025worldmirror,peng2025omnivggt,hy2026hy}, we adopt this design.

\vspace{1mm}
\noindent\textbf{Alternating-attention backbone and heads.}
Following~\cite{wang2025vggt,vggtomega2026}, we denote by $\attn(\boldsymbol a;\boldsymbol b)$ a multi-head attention and MLP block with queries $\boldsymbol a$ and keys/values $\boldsymbol b$, and write $\attn(\bz)=\attn(\bz;\bz)$.
The backbone stacks $L=24$ blocks ($\ell\in\{0,\dots,L-1\}$), each interleaving per-view frame attention $\bz_i'=\attn(\bz_i)$ with cross-frame attention.
Conventional dense architectures~\cite{wang2025vggt} apply all-to-all global attention $\bz'=\attn(\bz)$ over all $N(P+M)$ tokens in every cross-frame layer, whose $O(N^2(P+M)^2)$ cost is dominated by $O(N^2P^2)$ pairwise interactions among image tokens $\bx$; WorldMirror~3 instead adapts cross-frame attention to each stage (\cref{sec:method:allocation,sec:method:sparse}).
Finally, a camera head decodes $\bs$ into $\bg_i$ and a DPT depth head~\cite{ranftl2021vision} decodes multi-layer image tokens into $D_i$ and confidence maps; since the camera head acts only on compact $\bs$, calling it at intermediate layers adds minimal cost.

\subsection{Layer-Wise Attention Allocation}
\label{sec:method:allocation}

\begin{figure}[!t]
  \centering
  \includegraphics[width=0.94\linewidth]{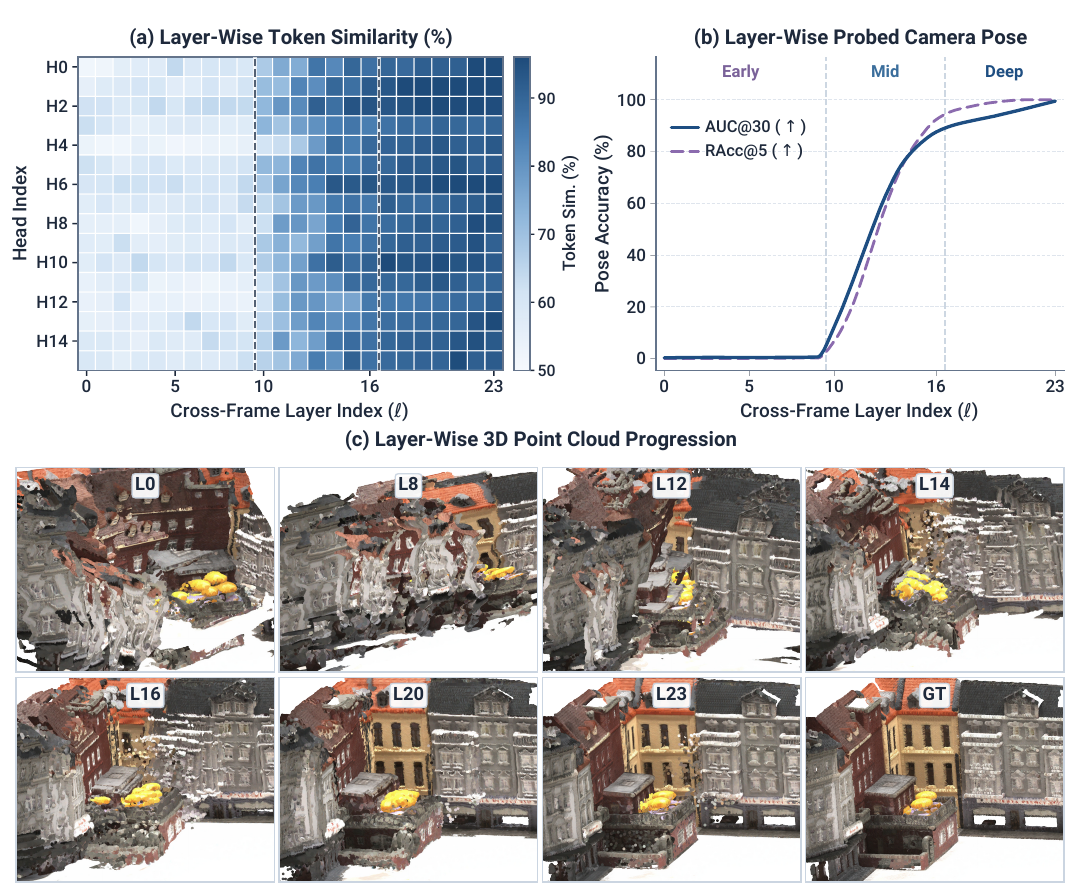}
  \caption{\textbf{Three-phase emergence of 3D geometry across depth.}
  \textbf{(a)}~Cross-view similarity of corresponding patch tokens across $24$ layers and $16$ heads.
  \textbf{(b)}~Probed camera pose accuracy across early ($\ell=0\text{--}9$), intermediate ($\ell=10\text{--}16$), and deep ($\ell=17\text{--}23$) stages.
  \textbf{(c)}~Point clouds from layer-wise probes.}
  \label{fig:probing}
\end{figure}

\noindent\textbf{Emergence of multi-view geometry.}
Uniformly sparsifying global attention across all layers degrades reconstruction accuracy~\cite{vggtomega2026}, which motivates asking where in the network dense patch-to-patch interaction is actually required.
To investigate this, we analyze a 24-layer dense backbone by measuring the cross-view cosine similarity of corresponding patch tokens across attention heads and training lightweight camera and depth probes on the frozen intermediate representations (\cref{fig:probing}).
As shown in \cref{fig:probing}, 3D geometry does not develop at a uniform rate across depth, but instead unfolds in three distinct stages.
In the early layers ($\ell=0,\dots,9$), cross-view patch similarity remains flat and probed camera accuracy stays near zero, indicating that early blocks align view-level feature distributions and coarse scene context rather than matching individual patches.
A sharp transition occurs across the intermediate layers ($\ell=10,\dots,16$), where cross-view correspondence similarity rises steeply and the probed depth maps and camera poses rapidly assemble from fragmented surfaces into a coherent global 3D structure.
By the end of this stage, the coarse-to-medium scene layout is largely established, and the deep layers ($\ell=17,\dots,23$) primarily refine local surface details and pose residuals.
Recent studies on multi-view transformers have also observed similar phenomena~\cite{stary2025understandingmultiviewtransformers,bratulic2025geometric,sun2026avggt}.

\vspace{1mm}
\noindent\textbf{Stage-aligned attention allocation.}
We align the cross-frame attention mechanism of WorldMirror~3 directly with this three-stage progression (\cref{fig:arch}).
In the early context-alignment stage ($\ell=0,\dots,9$), where dense patch correspondences have not yet formed, we replace all-to-all attention with lightweight \emph{register attention}:
\begin{equation}
  \bs'=\attn(\bs),\qquad \bx'=\bx,
  \label{eq:register_attn}
\end{equation}
interleaved with a single global attention layer every three blocks ($\ell\in\{1,4,7\}$) to periodically synchronize image features.
Under \cref{eq:register_attn}, cross-frame interaction is restricted to the $M=19$ special tokens at $O(N^2M^2)$ cost, while image tokens $\bx$ exchange context with $\bs'$ in the subsequent per-view frame attention layer.
Unlike VGGT-$\Omega$~\cite{vggtomega2026}, which attends only over register tokens, we include the camera token and optional intrinsics and extrinsics tokens in $\bs$ so that camera queries and input priors participate directly in early cross-view alignment.
We then concentrate dense global attention ($\bz'=\attn(\bz)$) in the intermediate stage ($\ell=10,\dots,16$) where cross-view correspondences and global 3D layout are actively formed, and switch in the deep refinement stage ($\ell=17,\dots,23$) to geometry-aware 3D sparse attention, leaving only 10 dense global layers across the entire 24-block backbone ($7\text{R}+10\text{G}+7\text{S}$).

\subsection{Geometry-Aware Sparse Attention}
\label{sec:method:sparse}

Once coarse 3D scene structure has emerged at the end of the intermediate stage at $\ell=16$, comparing every patch against all $NP$ patches across all views becomes largely redundant: to refine local surface geometry, a patch token primarily needs to interact with multi-view tokens that observe the \emph{same 3D neighborhood}, while retaining access to global camera and scene context.
We realize this in the deep stage across layers $\ell=17,\dots,23$ by using the network's own intermediate predictions to lift patch tokens into 3D space, grouping spatially adjacent patches via space-filling curve serialization, and coupling local 3D window attention with global special tokens, as illustrated in \cref{fig:arch}c.

\vspace{1mm}
\noindent\textbf{Self-bootstrapped 3D lifting and Hilbert serialization.}
At the end of the global stage at $\ell=16$ and again midway through the deep stage at $\ell=20$, we decode intermediate camera parameters $\bg_i$ by applying the shared camera head to $\bs$, and predict a patch-level depth $d_{ij}$ for each patch center $(u_{ij},v_{ij})$ via a lightweight MLP probe on $\bx$.
Both intermediate predictions are supervised during training, while the resulting 3D routing is computed with stop-gradient.
Using the patch-level camera intrinsics $\mathbf K_i$, world-to-camera rotation $\mathbf R_i$ (from $\bq_i$), and translation $\bt_i$ derived from $\bg_i$, each patch is lifted into the shared world coordinate frame:
\begin{equation}
  \bp_{ij}=\mathbf R_i^{\top}\big(d_{ij}\,\mathbf K_i^{-1}[u_{ij},v_{ij},1]^{\top}-\bt_i\big).
  \label{eq:lift}
\end{equation}
To group spatially adjacent patches across all $N$ views without expensive 3D nearest-neighbor searches, we normalize $\bp_{ij}$ with 2nd--98th percentile clipping---preventing depth outliers from distorting the grid---and map them to 1D indices along a space-filling Hilbert curve~\cite{wu2024ptv3}.
Sorting all $NP$ image tokens jointly by their Hilbert indices yields a single 1D sequence in which patches observing the same 3D region are placed contiguously, regardless of source view.

\vspace{1mm}
\noindent\textbf{Global--local coupled 3D window attention.}
We partition the Hilbert-sorted patch sequence into contiguous windows $\mathcal W$ of $W$ tokens (padding any remainder with masked tokens; forming a single global patch window when $NP\le W$).
Purely local window attention, however, would isolate spatial neighborhoods from one another and hinder global pose refinement.
We therefore formulate each 3D sparse attention layer as a two-step coupled update over the special tokens $\bs$ and the windowed patch tokens $\bx_{\mathcal W}$:
\begin{equation}
  \bs'=\attn(\bs;\bz),\qquad
  \bx_{\mathcal W}'=\attn\big(\bx_{\mathcal W};\,(\bx_{\mathcal W},\bs')\big).
  \label{eq:sparse_attn}
\end{equation}
First, the special tokens $\bs$ attend globally to all tokens $\bz$ across all views, aggregating scene-wide geometric context.
Second, within each window $\mathcal W$, the patch tokens $\bx_{\mathcal W}$ attend jointly to their local 3D window mates and to the updated global special tokens $\bs'$ under a single softmax, simultaneously enabling fine-grained multi-view surface refinement and global context propagation across windows.
To prevent boundary artifacts and error cascading from imperfect intermediate geometry, we alternate consecutive sparse layers between $(x,y,z)$ and transposed $(y,x,z)$ Hilbert axes and anneal coarse-to-fine windows from $W=4096$ ($\ell=17\text{--}20$, layer-$16$ geometry) to $W=2048$ ($\ell=21\text{--}23$, refreshed layer-$20$ geometry), where large windows tolerate moderate 3D routing errors while $\bs'$ provides cross-window recovery.

\vspace{1mm}
\noindent\textbf{Complexity and hardware efficiency.}
Within each sparse layer, windowed patch attention requires $O(NP(W+NM))$ operations and the global special-token update requires $O(N^2M(P+M))$, reducing the cross-frame complexity from $O(N^2P^2)$ to $O(NPW+N^2MP)$.
The patch-to-patch term $O(NPW)$ scales \emph{linearly} with the view count $N$, while the residual quadratic term from special tokens accounts for only $\approx 2M/P$ of dense global attention---just $3.7\%$ for $512\times 512$ images with $P=1024$.
Because all windows share a uniform size $W$, both steps in \cref{eq:sparse_attn} execute as standard batched FlashAttention-2 calls~\cite{dao2023flashattention2} without custom sparse kernels, and reuse the exact projection weights of global attention with zero additional backbone parameters.

\subsection{Semi-Supervised Training}
\label{sec:semi_supervised}

To broaden scene and motion diversity beyond labeled 3D datasets, we apply asymmetric-context self-distillation~\cite{huang2026self,zhao2026self} on unlabeled internet videos $\mathcal D_{\mathrm u}$, exploiting the fact that a dense video sequence $\mathcal V$ provides stronger multi-view geometric constraints than a sparse subset $\mathcal S\subsetneq\mathcal V$~\cite{huang2026self}.
Given an unlabeled video $\mathcal I\sim\mathcal D_{\mathrm u}$, a frozen teacher---initialized from supervised pretraining (\cref{sec:method:training})---processes all frames $\mathcal V$, while the student processes only the shared subset $\mathcal S$ with the same camera and depth heads.

The teacher supervises the student through two losses:
(i)~a reconstruction loss $\mathcal L_{\mathrm{rec}}$ that aligns student camera and depth predictions on $\mathcal S$ with teacher pseudo-labels after geometric alignment and confidence masking; and
(ii)~a correspondence loss $\mathcal L_{\mathrm{corr}}$ that distills dense matching cues from $\mathcal S$ to teacher-only frames $\mathcal V\setminus\mathcal S$.
For a query patch in $\mathcal S$ and a target frame in $\mathcal V\setminus\mathcal S$, the teacher derives a target distribution over the $P$ target patches plus a dustbin state from its 3D projections, assigning occluded queries to the dustbin.
Without running its backbone on $\mathcal V\setminus\mathcal S$, the student predicts the matching distribution by querying frozen teacher target keys (plus a learnable dustbin token) via a lightweight head and minimizes its KL divergence to the teacher target, down-weighting occluded queries (see supplement).

% Place Table 1 here (read on Page 5) so LaTeX positions it at the top of Page 6
\begin{table*}[t]
\centering
\caption{\textbf{Main results on SpatialBench.}
\emph{Time} is single-GPU all-view forward latency at $384\times 512$ (\texttt{--}: sequential per-frame pipelines~\cite{peng2026spatialbench}).
We mark \colorbox{bestblue}{\textbf{best}}, \colorbox{secondblue}{\underline{second-best}}, and single-GPU out-of-memory (\colorbox{oomred}{OOM}).}
\label{tab:sb_combined}
\resizebox{\textwidth}{!}{%
\renewcommand{\arraystretch}{1.10}
\setlength{\tabcolsep}{3.8pt}
\begin{tabular}{l c ccc cc cccc cccc}
\toprule
& & \multicolumn{3}{c}{\textbf{Time (s)}}
& \multicolumn{2}{c}{\textbf{Sparse}}
& \multicolumn{4}{c}{\textbf{Medium}}
& \multicolumn{4}{c}{\textbf{Dense}} \\
\cmidrule(lr){3-5} \cmidrule(lr){6-7} \cmidrule(lr){8-11} \cmidrule(lr){12-15}
\textbf{Method} & \textbf{\#Params (M)} & 600f$\downarrow$ & 1000f$\downarrow$ & 2000f$\downarrow$
& AbsRel$\downarrow$ & AUC@30$^{\circ}\uparrow$
& AbsRel$\downarrow$ & AUC@30$^{\circ}\uparrow$ & ATE$\downarrow$ & F-Score$\uparrow$
& AbsRel$\downarrow$ & AUC@30$^{\circ}\uparrow$ & ATE$\downarrow$ & F-Score$\uparrow$ \\
\midrule
\multicolumn{15}{l}{\cellcolor{catgray}\textit{Online, Streaming, and Test-Time Training}} \\
Spann3R~\cite{wang24spann3r} & 658.7 & -- & -- & -- & 0.274 & 0.329 & 0.252 & 0.361 & 4.312 & 0.254 & 0.315 & 0.246 & 26.48 & 0.159 \\
CUT3R~\cite{wang2025continuous} & 793.3 & -- & -- & -- & 0.196 & 0.519 & 0.189 & 0.469 & 2.676 & 0.286 & 0.260 & 0.165 & 25.54 & 0.109 \\
Stream3R~\cite{lan2025stream3r} & 1190.6 & -- & -- & -- & 0.117 & 0.597 & 0.240 & 0.364 & 6.756 & 0.323 & \cellcolor{oomred}OOM & \cellcolor{oomred}OOM & \cellcolor{oomred}OOM & \cellcolor{oomred}OOM \\
StreamVGGT~\cite{zhuo2025streaming} & 1256.5 & -- & -- & -- & 0.154 & 0.598 & 0.171 & 0.562 & 4.940 & 0.397 & 0.198 & 0.413 & 26.90 & 0.251 \\
TTT3R~\cite{chen2025ttt3r} & 793.3 & -- & -- & -- & 0.202 & 0.469 & 0.179 & 0.493 & 2.343 & 0.294 & 0.222 & 0.321 & 21.07 & 0.173 \\
\midrule
\multicolumn{15}{l}{\cellcolor{catgray}\textit{End-to-End Feed-Forward}} \\
Fast3R~\cite{yang2025fast3r} & 647.6 & 250.5 & 684.7 & \cellcolor{oomred}OOM & 0.260 & 0.392 & 0.255 & 0.386 & 6.582 & 0.300 & 0.331 & 0.232 & \cellcolor{secondblue}\underline{13.68} & 0.224 \\
FastVGGT~\cite{shen2025fastvggt} & 1157.9 & \cellcolor{secondblue}\underline{137.5} & \cellcolor{secondblue}\underline{341.1} & \cellcolor{oomred}OOM & 0.113 & 0.631 & 0.105 & 0.662 & 0.738 & 0.576 & 0.120 & \cellcolor{secondblue}\underline{0.588} & 19.23 & \cellcolor{secondblue}\underline{0.479} \\
MapAnything~\cite{keetha2025mapanything} & 1228.5 & 225.2 & \cellcolor{oomred}OOM & \cellcolor{oomred}OOM & 0.153 & 0.579 & 0.146 & 0.579 & 1.737 & 0.420 & \cellcolor{oomred}OOM & \cellcolor{oomred}OOM & \cellcolor{oomred}OOM & \cellcolor{oomred}OOM \\
VGGT~\cite{wang2025vggt} & 1256.5 & 438.7 & \cellcolor{oomred}OOM & \cellcolor{oomred}OOM & 0.105 & 0.700 & 0.125 & 0.687 & 0.727 & 0.661 & \cellcolor{oomred}OOM & \cellcolor{oomred}OOM & \cellcolor{oomred}OOM & \cellcolor{oomred}OOM \\
WorldMirror~\cite{liu2025worldmirror} & 1263.3 & 284.3 & \cellcolor{oomred}OOM & \cellcolor{oomred}OOM & 0.139 & 0.660 & 0.118 & 0.674 & 1.357 & 0.575 & \cellcolor{oomred}OOM & \cellcolor{oomred}OOM & \cellcolor{oomred}OOM & \cellcolor{oomred}OOM \\
WorldMirror 2.0~\cite{hy2026hy} & 1263.3 & 284.2 & \cellcolor{oomred}OOM & \cellcolor{oomred}OOM & 0.124 & 0.704 & 0.102 & 0.701 & 1.241 & 0.565 & \cellcolor{oomred}OOM & \cellcolor{oomred}OOM & \cellcolor{oomred}OOM & \cellcolor{oomred}OOM \\
$\pi^{3}$~\cite{wang2025pi} & 958.7 & 328.2 & 893.2 & \cellcolor{secondblue}\underline{3520.0} & 0.092 & 0.742 & 0.082 & 0.749 & \cellcolor{secondblue}\underline{0.565} & 0.649 & \cellcolor{secondblue}\underline{0.109} & 0.524 & 16.39 & 0.332 \\
DA3-Giant~\cite{depthanything3} & 1355.7 & 366.3 & \cellcolor{oomred}OOM & \cellcolor{oomred}OOM & 0.095 & 0.785 & 0.086 & 0.776 & 1.161 & \cellcolor{bestblue}\textbf{0.742} & \cellcolor{oomred}OOM & \cellcolor{oomred}OOM & \cellcolor{oomred}OOM & \cellcolor{oomred}OOM \\
VGGT-$\Omega$~\cite{vggtomega2026} & 1143.8 & 215.6 & 583.2 & \cellcolor{oomred}OOM & \cellcolor{bestblue}\textbf{0.077} & \cellcolor{secondblue}\underline{0.803} & \cellcolor{secondblue}\underline{0.067} & \cellcolor{secondblue}\underline{0.795} & 0.659 & 0.706 & \cellcolor{oomred}OOM & \cellcolor{oomred}OOM & \cellcolor{oomred}OOM & \cellcolor{oomred}OOM \\
\midrule
\textbf{WorldMirror~3 (Ours)} & 1152.6 & \cellcolor{bestblue}\textbf{97.3} & \cellcolor{bestblue}\textbf{238.7} & \cellcolor{bestblue}\textbf{883.1} & \cellcolor{secondblue}\underline{0.080} & \cellcolor{bestblue}\textbf{0.820} & \cellcolor{bestblue}\textbf{0.062} & \cellcolor{bestblue}\textbf{0.810} & \cellcolor{bestblue}\textbf{0.517} & \cellcolor{secondblue}\underline{0.728} & \cellcolor{bestblue}\textbf{0.072} & \cellcolor{bestblue}\textbf{0.757} & \cellcolor{bestblue}\textbf{11.62} & \cellcolor{bestblue}\textbf{0.724} \\
\bottomrule
\end{tabular}%
}
\end{table*}

\subsection{Training Data and Objectives}
\label{sec:method:training}

We train WorldMirror~3 on $57$ labeled multi-view datasets and $2.2\mathrm{M}$ unlabeled video clips $\mathcal D_{\mathrm u}$ across varied aspect ratios and resolutions, providing camera intrinsics and extrinsics priors independently with probability $0.3$.
Training proceeds in three stages:
(1)~supervised pretraining ($\le 64$ views per scene, $150\mathrm{K}$ steps);
(2)~joint semi-supervised self-distillation on labeled data and $\mathcal D_{\mathrm u}$ ($50\mathrm{K}$ steps); and
(3)~supervised long-horizon extension ($24\text{--}320$ views, $50\mathrm{K}$ steps) enabled by sequence-and-context parallelism and the memory savings of register and 3D sparse attention.

On labeled data, we supervise both the final predictions and the intermediate probes at layers $\ell\in\{16,20\}$:
\begin{equation}
  \mathcal L_{\mathrm{sup}}=\lambda_{\mathrm{cam}}\mathcal L_{\mathrm{cam}}+\mathcal L_{\mathrm{depth}}+\lambda_{\mathrm{aux}}\textstyle\sum_{\ell\in\{16,20\}}\mathcal L_{\mathrm{depth}}^{\ell},
  \label{eq:sup_loss}
\end{equation}
where $\mathcal L_{\mathrm{cam}}=\mathcal L_{\mathrm{cam}}^{23}+0.5\cdot\tfrac{1}{2}(\mathcal L_{\mathrm{cam}}^{16}+\mathcal L_{\mathrm{cam}}^{20})$ combines the final $\ell_1$ camera loss with $0.5\times$ the routing-layer mean ($\lambda_{\mathrm{cam}}=5$), $\mathcal L_{\mathrm{depth}}$ combines confidence-weighted depth and gradient losses~\cite{wang2025vggt} with normal consistency and unprojected 3D point-cloud losses, and $\mathcal L_{\mathrm{depth}}^{\ell}$ supervises the patch-depth probes ($\lambda_{\mathrm{aux}}=0.5$).
Stage~2 optimizes the joint objective ($\lambda_{\mathrm{corr}}=0.005$):
\begin{equation}
  \mathcal L=\mathcal L_{\mathrm{sup}}+
  \mathbb E_{\mathcal I,\mathcal S}\!\left[
  \mathcal L_{\mathrm{rec}}+\lambda_{\mathrm{corr}}\mathcal L_{\mathrm{corr}}\right],
  \label{eq:ss_total}
\end{equation}
anchoring geometric accuracy to labeled data during fixed-teacher video distillation.

\section{Experiments}
\label{sec:experiments}

\subsection{Experimental Setup}
\label{sec:exp:setup}

WorldMirror~3 ($1.15\mathrm{B}$ parameters; $C=1024$, $16$ heads) follows the three-stage schedule in \cref{sec:method:training} using AdamW with cosine decay on $64$ NVIDIA H20 GPUs in \texttt{bfloat16}, Hybrid-Shard FSDP, and $8$-way sequence/context parallelism.
We evaluate perspective reconstruction on SpatialBench~\cite{peng2026spatialbench} ($19$ datasets, $546$ scenes) across \emph{Sparse}, \emph{Medium}, and \emph{Dense} regimes, and zero-shot $360^{\circ}$ panoramic reconstruction on Matterport3D~\cite{chang2017matterport3d}, Stanford2D3D~\cite{armeni2017joint}, and PanoCity~\cite{guo2026panovggt}.
Unless stated otherwise, all experiments are evaluated \emph{without} camera priors. More details can be found in the \textbf{Supplementary Material}.

\subsection{Comparison with State-of-the-Art Methods}
\label{sec:exp:benchmark}

\begin{table}[!t]
\centering
\caption{\textbf{SpatialBench (\emph{Dense}) \vs multi-GPU \emph{CP/SP} baselines.}}
\label{tab:sb_dense_cpsp}
\resizebox{\columnwidth}{!}{%
\renewcommand{\arraystretch}{1.05}
\setlength{\tabcolsep}{4.5pt}
\begin{tabular}{l c cccc}
\toprule
\textbf{Method} & \textbf{GPUs} & \textbf{AbsRel}$\downarrow$ & \textbf{AUC@30$^{\circ}$}$\uparrow$ & \textbf{ATE}$\downarrow$ & \textbf{F-Score}$\uparrow$ \\
\midrule
VGGT~\cite{wang2025vggt} (\textit{CP/SP}) & Multi & 0.155 & 0.576 & 19.89 & 0.522 \\
VGGT-$\Omega$~\cite{vggtomega2026} (\textit{CP/SP}) & Multi & \cellcolor{secondblue}\underline{0.084} & \cellcolor{secondblue}\underline{0.679} & \cellcolor{secondblue}\underline{15.96} & \cellcolor{secondblue}\underline{0.561} \\
\midrule
\textbf{WorldMirror~3 (Ours)} & \textbf{Single} & \cellcolor{bestblue}\textbf{0.072} & \cellcolor{bestblue}\textbf{0.757} & \cellcolor{bestblue}\textbf{11.62} & \cellcolor{bestblue}\textbf{0.724} \\
\bottomrule
\end{tabular}%
}
\vspace{-1.5mm}
\end{table}

\begin{table*}[t]
\centering
\caption{\textbf{Zero-shot $360^\circ$ panoramic reconstruction without camera priors.}
$R_{\mathrm{mean}}$ and $T_{\mathrm{mean}}$ are in degrees; \emph{Overall} is Chamfer error.
In-domain PanoVGGT (\gcell{gray}) trains on panoramas; \colorbox{bestblue}{\textbf{best}} and \colorbox{secondblue}{\underline{second-best}} perspective-trained results are highlighted.}
\label{tab:pano_comparison}
\resizebox{\textwidth}{!}{%
\renewcommand{\arraystretch}{1.10}
\setlength{\tabcolsep}{4.0pt}
\begin{tabular}{l*{15}{c}}
\toprule
& \multicolumn{5}{c}{\textbf{Matterport3D} (Indoor)}
& \multicolumn{5}{c}{\textbf{Stanford2D3D} (Indoor)}
& \multicolumn{5}{c}{\textbf{PanoCity} (Outdoor)} \\
\cmidrule(lr){2-6}
\cmidrule(lr){7-11}
\cmidrule(lr){12-16}
\textbf{Method}
& AUC@30$^{\circ}\uparrow$
& $R_{\mathrm{mean}}\downarrow$
& $T_{\mathrm{mean}}\downarrow$
& AbsRel$\downarrow$
& $\delta_{1.25}\uparrow$
& AUC@30$^{\circ}\uparrow$
& $R_{\mathrm{mean}}\downarrow$
& $T_{\mathrm{mean}}\downarrow$
& AbsRel$\downarrow$
& $\delta_{1.25}\uparrow$
& AUC@30$^{\circ}\uparrow$
& $R_{\mathrm{mean}}\downarrow$
& $T_{\mathrm{mean}}\downarrow$
& AbsRel$\downarrow$
& Overall$\downarrow$ \\
\midrule
\multicolumn{16}{l}{\cellcolor{catgray}\textit{(a) Panorama-Specific Models (In-Domain Panoramic Training)}} \\
\gcell{PanoVGGT~\cite{guo2026panovggt}}
& \gcell{0.9090}
& \gcell{1.797}
& \gcell{2.527}
& \gcell{0.0657}
& \gcell{0.9639}
& \gcell{0.9586}
& \gcell{5.372}
& \gcell{1.024}
& \gcell{0.0379}
& \gcell{0.9725}
& \gcell{0.9998}
& \gcell{0.094}
& \gcell{0.138}
& \gcell{0.0194}
& \gcell{1.7212} \\
\midrule
\multicolumn{16}{l}{\cellcolor{catgray}\textit{(b) Generalizable Feed-Forward Models (Zero-shot)}} \\
VGGT~\cite{wang2025vggt} & 0.2970 & 29.353 & 16.721 & 0.2506 & 0.6732 & 0.6511 & 12.004 & 8.880 & 0.0799 & 0.9260 & 0.8124 & 3.737 & 5.195 & 0.1157 & 1.6330 \\
VGGT-$\Omega$~\cite{vggtomega2026}
& \cellcolor{secondblue}\underline{0.8736}
& \cellcolor{secondblue}\underline{4.996}
& \cellcolor{secondblue}\underline{4.168}
& 0.0681
& 0.9665
& \cellcolor{secondblue}\underline{0.9108}
& \cellcolor{secondblue}\underline{2.526}
& \cellcolor{secondblue}\underline{2.422}
& 0.0893
& 0.9277
& 0.8450
& 3.261
& 4.439
& \cellcolor{secondblue}\underline{0.0508}
& \cellcolor{secondblue}\underline{1.5149} \\
DA3-Giant~\cite{depthanything3} & 0.7581 & 9.433 & 7.066 & 0.0823 & 0.9493 & 0.7511 & 6.904 & 6.072 & 0.1044 & 0.8883 & 0.5796 & 9.048 & 11.496 & 0.0689 & 2.8318 \\
WorldMirror 2.0~\cite{hy2026hy}
& 0.8205
& 7.054
& 5.556
& \cellcolor{secondblue}\underline{0.0648}
& \cellcolor{secondblue}\underline{0.9671}
& 0.8213
& 4.840
& 4.186
& \cellcolor{secondblue}\underline{0.0711}
& \cellcolor{secondblue}\underline{0.9398}
& \cellcolor{secondblue}\underline{0.8508}
& \cellcolor{secondblue}\underline{2.764}
& \cellcolor{secondblue}\underline{4.212}
& 0.0617
& 1.8105 \\
\textbf{WorldMirror~3 (Ours)}
& \cellcolor{bestblue}\textbf{0.9371}
& \cellcolor{bestblue}\textbf{3.942}
& \cellcolor{bestblue}\textbf{2.964}
& \cellcolor{bestblue}\textbf{0.0591}
& \cellcolor{bestblue}\textbf{0.9677}
& \cellcolor{bestblue}\textbf{0.9883}
& \cellcolor{bestblue}\textbf{0.578}
& \cellcolor{bestblue}\textbf{0.659}
& \cellcolor{bestblue}\textbf{0.0447}
& \cellcolor{bestblue}\textbf{0.9683}
& \cellcolor{bestblue}\textbf{0.9930}
& \cellcolor{bestblue}\textbf{0.349}
& \cellcolor{bestblue}\textbf{0.531}
& \cellcolor{bestblue}\textbf{0.0306}
& \cellcolor{bestblue}\textbf{0.4514} \\
\bottomrule
\end{tabular}%
}
\vspace{-1.5mm}
\end{table*}

\noindent\textbf{Multi-view reconstruction on SpatialBench.}
In \cref{tab:sb_combined} ($10$ of $24$ global layers), WorldMirror~3 achieves the best pose in \emph{Sparse} and leads depth, pose, and trajectory in \emph{Medium}, beating VGGT and VGGT-$\Omega$ while running $4.5\times$ and $2.2\times$ faster ($600\text{f}$).
In \emph{Dense} ($100\text{--}1{,}800\text{f}$), DPT-based dense models (VGGT, VGGT-$\Omega$) hit single-GPU OOM; $\pi^3$ fits with fewer global-layer parameters and no multi-scale DPT head, yet degrades sharply alongside streaming, TTT, and sparse baselines.
Against multi-GPU \emph{CP/SP} VGGT and VGGT-$\Omega$ (\cref{tab:sb_dense_cpsp}), single-GPU WorldMirror~3 ($320$-view training) leads all metrics ($11.62$ \vs $19.89$ $\mathrm{ATE}$, $0.724$ \vs $0.561$ $\mathrm{F\text{-}Score}$).
Across static and dynamic subsets (see supplement), it remains strong on static scenes and gains even more on dynamic ones (\eg, \emph{Dense} dynamic $\mathrm{AUC}@30^{\circ}$ of $0.696$ \vs $0.608$ for VGGT-$\Omega$ and $0.482$ for VGGT).

\vspace{0.5mm}
\noindent\textbf{Panoramic $360^{\circ}$ reconstruction.}
In \cref{tab:pano_comparison}, perspective models are evaluated zero-shot on 360° panoramas via cubemap decomposition. PanoVGGT~\cite{guo2026panovggt}, which is trained directly on panoramic data, is reported in gray as an in-domain reference. Among zero-shot methods, WorldMirror 3 leads all 15 metrics, reducing pose and 3D errors by more than 3× relative to VGGT-$\Omega$ on Stanford2D3D and PanoCity, and even surpasses in-domain PanoVGGT in indoor $\mathrm{AUC}@30^{\circ}$ and in 3D quality on PanoCity.

\begin{figure}[!t]
  \centering
  \includegraphics[width=0.90\linewidth]{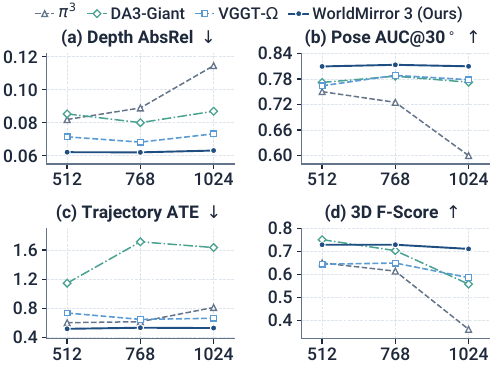}
  \vspace{-1.0mm}
  \caption{\textbf{Multi-resolution generalization on SpatialBench (\emph{Medium}).}
  Patch-$16$ and patch-$14$ models are evaluated at widths $\{512, 768, 1024\}$ and $\{518, 770, 1022\}$, respectively.}
  \label{fig:multi_res}
  \vspace{-3.8mm}
\end{figure}
\vspace{0.5mm}
\noindent\textbf{Multi-resolution generalization.}
In \cref{fig:multi_res}, scaling input width from $\sim 512$ to $1024$ causes sharp degradation in prior feed-forward models, such as $\pi^3$ in camera pose and DA3-Giant in 3D surface quality.
In contrast, WorldMirror~3 remains stable across resolutions and leads all metrics at widths $768$ and $1024$, while using $2.7\times$ less peak memory than DA3-Giant and running $>3.4\times$ faster than $\pi^3$ and DA3-Giant at width $1024$.

\subsection{Evaluation with Different Prior Configurations}
\label{sec:exp:prior}

In \cref{tab:prior_config}, even without camera priors (\emph{None}), WorldMirror~3 outperforms all fully calibrated baselines (\emph{Intr.\ + Extr.}) in both depth and 3D point cloud quality.
Supplying \emph{Intrinsics} resolves focal-length ambiguity to sharpen depth, while \emph{Extrinsics} anchors multi-view alignment; combining both yields the best performance across all metrics.

% =========================================================================
% Table 3: Single-Column Evaluation under Different Camera Prior Configurations
% =========================================================================
\begin{table}[!tb]
\centering
\caption{\textbf{Optional camera priors on SpatialBench (\emph{Medium}).}}
\label{tab:prior_config}
\resizebox{\columnwidth}{!}{%
\renewcommand{\arraystretch}{1.08}
\setlength{\tabcolsep}{3.4pt}
\begin{tabular}{l l cc cccc}
\toprule
& & \multicolumn{2}{c}{\textbf{Depth}}
& \multicolumn{4}{c}{\textbf{3D Point Cloud (w/ Pred. Cam.)}} \\
\cmidrule(lr){3-4} \cmidrule(lr){5-8}
\textbf{Method} & \textbf{Prior}
& AbsRel$\downarrow$ & $\delta_{1.25}\uparrow$
& Acc.$\downarrow$ & Comp.$\downarrow$ & Overall$\downarrow$ & F-Score$\uparrow$ \\
\midrule
MapAnything~\cite{keetha2025mapanything} & None & 0.146 & 0.856 & 0.119 & 0.109 & 0.114 & 0.420 \\
MapAnything~\cite{keetha2025mapanything} & Intr. + Extr. & 0.126 & 0.883 & 0.124 & 0.097 & 0.108 & 0.521 \\
\midrule
OmniVGGT~\cite{peng2025omnivggt} & None & 0.111 & 0.889 & 0.107 & 0.103 & 0.104 & 0.595 \\
OmniVGGT~\cite{peng2025omnivggt} & Intr. + Extr. & 0.108 & 0.886 & 0.067 & 0.082 & 0.073 & 0.673 \\
\midrule
WorldMirror~\cite{liu2025worldmirror} & None & 0.118 & 0.860 & 0.086 & 0.094 & 0.090 & 0.576 \\
WorldMirror~\cite{liu2025worldmirror} & Intr. + Extr. & 0.101 & 0.884 & 0.074 & 0.081 & 0.077 & 0.664 \\
\midrule
\textbf{WorldMirror~3} & None & 0.062 & 0.947 & \cellcolor{secondblue}\underline{0.064} & 0.071 & 0.067 & 0.728 \\
\textbf{WorldMirror~3} & Intrinsics & \cellcolor{secondblue}\underline{0.059} & \cellcolor{secondblue}\underline{0.949} & \cellcolor{secondblue}\underline{0.064} & 0.070 & 0.067 & 0.740 \\
\textbf{WorldMirror~3} & Extrinsics & 0.061 & \cellcolor{secondblue}\underline{0.949} & \cellcolor{bestblue}\textbf{0.059} & \cellcolor{secondblue}\underline{0.067} & \cellcolor{secondblue}\underline{0.063} & \cellcolor{secondblue}\underline{0.744} \\
\textbf{WorldMirror~3} & Intr. + Extr. & \cellcolor{bestblue}\textbf{0.057} & \cellcolor{bestblue}\textbf{0.952} & \cellcolor{bestblue}\textbf{0.059} & \cellcolor{bestblue}\textbf{0.065} & \cellcolor{bestblue}\textbf{0.062} & \cellcolor{bestblue}\textbf{0.760} \\
\bottomrule
\end{tabular}%
}
\end{table}

\subsection{Scalability and Efficiency Analysis}
\label{sec:exp:scaling}

\begin{figure}[!t]
  \centering
  \includegraphics[width=\linewidth]{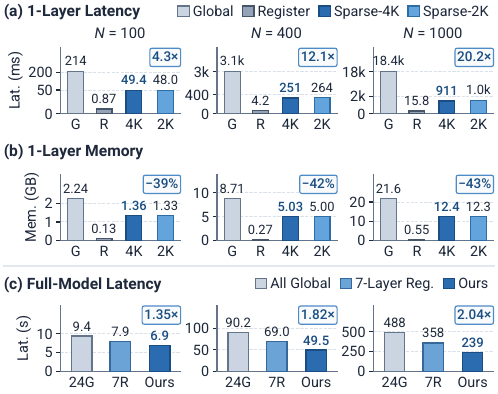}
  \caption{\textbf{Efficiency scaling with view count $N$} ($384\times 512$, single H20 GPU, \texttt{bfloat16}) for single-layer attention \textbf{(a, b)} and the full model \textbf{(c)}.}
  \label{fig:scaling}
  \vspace{-2.5mm}
\end{figure}

In \cref{fig:scaling}a--b, single-layer Global Attention scales quadratically with view count $N$, whereas Register Attention incurs negligible cost ($-97\%$ memory) and 3D Sparse Attention scales nearly linearly ($20.2\times$ faster, $-43\%$ memory at $N=1{,}000$).
During training ($384\times 512$, $N=256$, \texttt{bfloat16}), following~\cite{vggtomega2026}, our $7\text{R}+10\text{G}+7\text{S}$ backbone cuts FLOPs by $52\%$ and cross-frame activation memory by $41\%$ ($26\%$ backbone) over $24\text{G}$; removing VGGT's full-resolution convolutional point-map and tracking heads~\cite{vggtomega2026} further cuts whole-model FLOPs by $53\%$ and memory by $74\%$.
At inference, full-model latency at $N=1{,}000$ (\cref{fig:scaling}c) is $2.04\times$ and $1.50\times$ faster than $24\text{G}$ and $7\text{R}+17\text{G}$; at $N=2{,}000$ (\cref{tab:sb_combined}), WorldMirror~3 runs on one GPU in $883\,\mathrm{s}$ ($4.0\times$ faster than $\pi^3$) with only $64.4\,\mathrm{GiB}$ peak memory---fitting even on an $80\,\mathrm{GB}$ GPU---while Fast3R, FastVGGT, and VGGT-$\Omega$ hit OOM.

\subsection{Ablation Studies}
\label{sec:exp:ablation}

\begin{table}[!tb]
\centering
\caption{\textbf{Architecture ablations on SpatialBench (\emph{Medium}).}
All variants are trained for 100K steps.}
\label{tab:ablation_arch}
\resizebox{\columnwidth}{!}{%
\renewcommand{\arraystretch}{1.00}
\setlength{\tabcolsep}{3.5pt}
\begin{tabular}{l cc cc c}
\toprule
\textbf{Configuration}
& \textbf{AbsRel}$\downarrow$
& $\boldsymbol{\delta}_{1.25}\uparrow$
& \textbf{AUC@30$^{\circ}$}$\uparrow$
& \textbf{ATE}$\downarrow$
& \textbf{F-Score}$\uparrow$ \\
\midrule
\multicolumn{6}{l}{\cellcolor{catgray}\textit{(a) Cross-Frame Attention Allocation (\textbf{Ours}: $7\text{R}+10\text{G}+7\text{S}$)}} \\
All Global ($24\text{G}$) & \cellcolor{bestblue}\textbf{0.0734} & \cellcolor{bestblue}\textbf{0.9412} & 0.7955 & 0.5596 & 0.7028 \\
$7\text{R}+17\text{G}$ (w/o 3D Sparse) & 0.0739 & 0.9404 & 0.7951 & 0.5612 & 0.7026 \\
$7\text{R}+10\text{G}+7\text{S}$ (w/o Cam.\ in Reg.) & 0.0751 & 0.9388 & 0.7918 & 0.5710 & 0.7004 \\
\ifdefined\isarxivsinglepdf
$10\text{R}+7\text{G}+7\text{S}$ (All Early Reg.) & 0.0758 & 0.9406 & 0.7939 & 0.6273 & 0.6848 \\
$14\text{R}+10\text{G}+0\text{S}$ (Deep Reg.) & 0.0809 & 0.9346 & 0.7616 & 0.6434 & 0.6610 \\
\fi
\midrule
\multicolumn{6}{l}{\cellcolor{catgray}\textit{(b) 3D Window Size Schedule (\textbf{Ours}: $4096\to 2048$)}} \\
Uniform $(2048,\, 2048)$ & 0.0764 & 0.9359 & 0.7909 & 0.5765 & 0.7012 \\
Uniform $(4096,\, 4096)$ & 0.0738 & 0.9408 & \cellcolor{secondblue}\underline{0.7982} & \cellcolor{secondblue}\underline{0.5512} & \cellcolor{secondblue}\underline{0.7042} \\
\midrule
\multicolumn{6}{l}{\cellcolor{catgray}\textit{(c) Geometry Prediction \& Refresh Layers (\textbf{Ours}: $\ell\in\{16,20\}$)}} \\
Early Split ($\ell\in\{15,20\}$) & 0.0754 & 0.9384 & 0.7871 & 0.5742 & 0.6943 \\
No Refresh ($\ell=16$ only) & 0.0747 & 0.9396 & 0.7962 & 0.5618 & 0.7015 \\
Three-Step ($\ell\in\{16,18,21\}$) & 0.0750 & 0.9391 & 0.7952 & 0.5645 & 0.7008 \\
\midrule
\multicolumn{6}{l}{\cellcolor{catgray}\textit{(d) Global--Local Special-Token Coupling (\textbf{Ours}: Full, \cref{eq:sparse_attn})}} \\
Isolated Windows & 0.0762 & 0.9367 & 0.7916 & 0.5864 & 0.6867 \\
w/o $\bs\leftarrow\bz$ Aggregation & 0.0749 & 0.9394 & 0.7958 & 0.5680 & 0.6968 \\
w/o $\bx_{\mathcal W}\leftarrow\bs'$ Context & 0.0753 & 0.9386 & 0.7935 & 0.5715 & 0.6980 \\
\midrule
\textbf{WorldMirror~3 (Ours)} & \cellcolor{secondblue}\underline{0.0736} & \cellcolor{secondblue}\underline{0.9409} & \cellcolor{bestblue}\textbf{0.7987} & \cellcolor{bestblue}\textbf{0.5460} & \cellcolor{bestblue}\textbf{0.7063} \\
\bottomrule
\end{tabular}%
}
\vspace{-2.5mm}
\end{table}

\begin{table}[!t]
\centering
\captionsetup{type=figure}
\includegraphics[width=\linewidth]{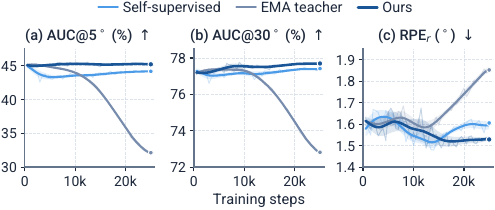}\vspace{-1.0mm}
\caption{\textbf{Pose progression in semi-supervised training} ($\mathrm{AUC}$ in $\%$, $\mathrm{RPE}_r$ in degrees) for the variants in \cref{tab:mirror3:main}.}
\label{fig:mirror3:training}
\vspace{-1.5mm}
\end{table}

\begin{figure*}[!t]
  \centering
  \ifdefined\isarxivsinglepdf
    \includegraphics[width=\textwidth]{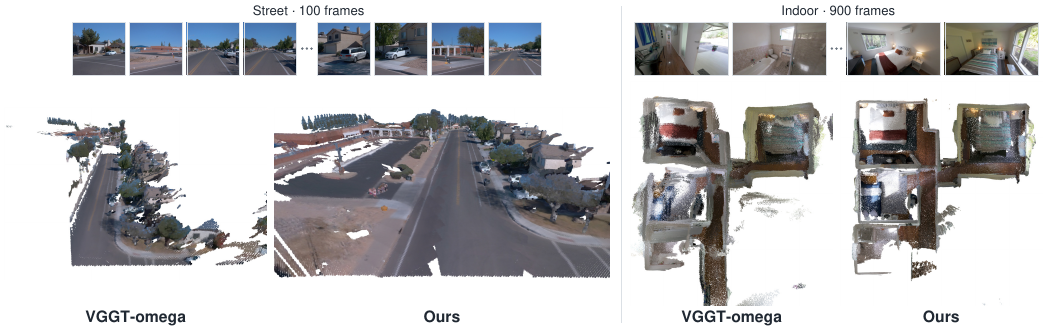}
    \vspace{-1.0mm}
  \else
    \includegraphics[width=0.87\textwidth]{Figures/qualitative_comparison.pdf}
    \vspace{-1.8mm}
  \fi
\caption{\textbf{Qualitative comparisons without camera priors.}
From uncalibrated views (top), VGGT-$\Omega$~\cite{vggtomega2026} yields incomplete street geometry ($100\text{f}$, left) and drifted layouts ($900\text{f}$, right, ceiling removed), while WorldMirror~3 recovers the full street and a crisp floor plan.}
  \label{fig:qualitative}
  \ifdefined\isarxivsinglepdf\vspace{-1.0mm}\else\vspace{-2.5mm}\fi
\end{figure*}

\noindent\textbf{Three-stage attention and 3D sparse attention.}
\Cref{tab:ablation_arch} validates our architecture:
(a)~Replacing early global layers with register attention ($7\text{R}+17\text{G}$) matches dense $24\text{G}$ at $1.36\times$ lower latency ($N=1{,}000$, \cref{fig:scaling}c), while omitting camera tokens hurts pose; adding deep 3D sparse attention ($7\text{R}+10\text{G}+7\text{S}$) preserves depth and improves pose, trajectory, and surface quality by suppressing false cross-view matches.\ifdefined\isarxivsinglepdf\ We further test whether register attention can replace either the interleaved early global layers or the deep 3D sparse layers under identical data and compute budgets:
replacing all ten early layers ($\ell=0\text{--}9$) with register attention ($10\text{R}+7\text{G}+7\text{S}$, removing global layers at $\ell\in\{1,4,7\}$) retains strong depth inliers and coarse pose ($\delta_{1.25}$: $0.9406$ vs.\ $0.9409$; $\mathrm{AUC}@30^{\circ}$: $0.7939$ vs.\ $0.7987$), confirming that early blocks primarily align view-level context (\cref{fig:probing}), yet dropping early patch synchronization entirely increases trajectory drift ($\mathrm{ATE}$: $0.5460\to 0.6273$) and lowers surface completeness ($\mathrm{F\text{-}Score}$: $0.7063\to 0.6848$), motivating our interleaved $7\text{R}+3\text{G}$ early stage.
Conversely, replacing the seven deep layers ($\ell=17\text{--}23$) with register attention ($14\text{R}+10\text{G}+0\text{S}$) degrades every metric sharply ($\mathrm{AbsRel}$: $0.0736\to 0.0809$; $\mathrm{AUC}@30^{\circ}$: $0.7987\to 0.7616$, $-3.71$ pts; $\mathrm{ATE}\to 0.6434$; $\mathrm{F\text{-}Score}$: $0.7063\to 0.6610$, $-4.53$ pts), confirming that compact token exchange largely suffices in early layers whereas deep geometric refinement requires direct patch-to-patch attention within local 3D neighborhoods.\fi\ 
(b)~Coarse-to-fine annealing $(4096\to 2048)$ beats uniform windows by filtering distant outliers in deeper layers.
(c)~Routing from $\ell=16$ beats $\ell=15$ (\cf \cref{fig:probing}), and refreshing once at $\ell=20$ beats static ($\ell=16$) or three-step updates.
(d)~Dropping $\bs\leftarrow\bz$ or $\bx_{\mathcal W}\leftarrow\bs'$ hurts pose and surface quality, as special tokens bridge 3D windows.

\vspace{0.5mm}
\noindent\textbf{Semi-supervised training framework.}
In \cref{tab:mirror3:main,fig:mirror3:training}, even with $\mathcal L_{\mathrm{sup}}$, the online \emph{EMA Teacher} ($0.999$) degrades in late validation ($\mathrm{AUC}@5^{\circ}$ drops to $0.3213$), while \emph{Self-Supervised} (frozen, w/o $\mathcal L_{\mathrm{sup}}$) stays stable but lacks ground-truth anchoring; pairing a frozen teacher with $\mathcal L_{\mathrm{sup}}$ (\cref{eq:ss_total}) yields more stable validation performance under this setup and the best depth and pose.

\begin{table}[!t]
\centering
\caption{\textbf{Semi-supervised training ablation on SpatialBench (\emph{Medium}).}
All variants train for $25\mathrm{K}$ steps on $8$ GPUs from a shared initialization ($\mathrm{RPE}_r$ in degrees).}
\label{tab:mirror3:main}
\resizebox{\columnwidth}{!}{%
\renewcommand{\arraystretch}{1.00}
\setlength{\tabcolsep}{3.5pt}
\begin{tabular}{l ccc cccc}
\toprule
& \multicolumn{3}{c}{\textbf{Depth}}
& \multicolumn{4}{c}{\textbf{Camera Pose}} \\
\cmidrule(lr){2-4}
\cmidrule(lr){5-8}
\textbf{Training Strategy}
& AbsRel$\downarrow$
& $\delta_{1.25}\uparrow$
& $\delta_{1.10}\uparrow$
& AUC@30$^{\circ}\uparrow$
& AUC@5$^{\circ}\uparrow$
& RPE$_r\downarrow$
& RPE$_t\downarrow$ \\
\midrule
Self-Supervised (Frozen, w/o Sup.)
& \cellcolor{secondblue}\underline{0.089} & \cellcolor{secondblue}\underline{0.9251} & \cellcolor{bestblue}\textbf{0.8216}
& \cellcolor{secondblue}\underline{0.7741} & \cellcolor{secondblue}\underline{0.4417} & \cellcolor{secondblue}\underline{1.61} & 0.176 \\
EMA Teacher + Sup.
& 0.092 & \cellcolor{bestblue}\textbf{0.9261} & \cellcolor{secondblue}\underline{0.7986}
& 0.7281 & 0.3213 & 1.85 & \cellcolor{secondblue}\underline{0.175} \\
\textbf{Frozen Teacher + Sup.\ (Ours)}
& \cellcolor{bestblue}\textbf{0.088}
& \cellcolor{bestblue}\textbf{0.9261}
& \cellcolor{bestblue}\textbf{0.8216}
& \cellcolor{bestblue}\textbf{0.7770}
& \cellcolor{bestblue}\textbf{0.4522}
& \cellcolor{bestblue}\textbf{1.53}
& \cellcolor{bestblue}\textbf{0.165} \\
\bottomrule
\end{tabular}%
}
\vspace{-4.5mm}
\end{table}

\vspace{0.5mm}
\noindent\textbf{Three-stage training progression.}
In \cref{tab:ablation_stages}, Stage-2 video distillation slightly degrades depth ($\mathrm{AbsRel}$: $0.072\to 0.078$ in \emph{Medium}, $0.085\to 0.093$ in \emph{Dense}) due to noisier pseudo-depths, yet boosts pose and trajectory---especially in \emph{Dense} ($\mathrm{AUC}@30^{\circ}$: $0.726\to 0.744$, $\mathrm{ATE}$: $14.50\to 12.80$)---via motion cues; Stage~3 ($24\text{--}320\text{f}$) then sharpens depth and improves all metrics.

\begin{table}[!t]
\centering
\caption{\textbf{Three-stage training progression on SpatialBench.}}
\label{tab:ablation_stages}
\resizebox{\columnwidth}{!}{%
\renewcommand{\arraystretch}{1.05}
\setlength{\tabcolsep}{2.6pt}
\begin{tabular}{l cccc cccc}
\toprule
& \multicolumn{4}{c}{\textbf{Medium}}
& \multicolumn{4}{c}{\textbf{Dense}} \\
\cmidrule(lr){2-5}
\cmidrule(lr){6-9}
\textbf{Stage}
& AbsRel$\downarrow$ & AUC@30$^{\circ}\uparrow$ & ATE$\downarrow$ & F-Score$\uparrow$
& AbsRel$\downarrow$ & AUC@30$^{\circ}\uparrow$ & ATE$\downarrow$ & F-Score$\uparrow$ \\
\midrule
Stage~1
& \cellcolor{secondblue}\underline{0.072} & 0.795 & 0.549 & \cellcolor{secondblue}\underline{0.707}
& \cellcolor{secondblue}\underline{0.085} & 0.726 & 14.50 & 0.679 \\
Stage~2
& 0.078 & \cellcolor{bestblue}\textbf{0.810} & \cellcolor{secondblue}\underline{0.547} & 0.706
& 0.093 & \cellcolor{secondblue}\underline{0.744} & \cellcolor{secondblue}\underline{12.80} & \cellcolor{secondblue}\underline{0.681} \\
\textbf{Stage~3}
& \cellcolor{bestblue}\textbf{0.062}
& \cellcolor{bestblue}\textbf{0.810}
& \cellcolor{bestblue}\textbf{0.517}
& \cellcolor{bestblue}\textbf{0.728}
& \cellcolor{bestblue}\textbf{0.072}
& \cellcolor{bestblue}\textbf{0.757}
& \cellcolor{bestblue}\textbf{11.62}
& \cellcolor{bestblue}\textbf{0.724} \\
\bottomrule
\end{tabular}%
}
\vspace{-1.5mm}
\end{table}

\subsection{Qualitative Comparisons}
\label{sec:exp:qualitative}

\Cref{fig:qualitative} compares WorldMirror~3 with VGGT-$\Omega$~\cite{vggtomega2026} without camera priors on a $100$-frame street scene and a $900$-frame multi-room walkthrough.
On the street scene, VGGT-$\Omega$ reconstructs only a fragmented, incomplete stretch of the road and misses adjacent parking areas and buildings, whereas WorldMirror~3 recovers the complete street corridor.
Across the $900$-frame indoor walkthrough, VGGT-$\Omega$ accumulates trajectory drift and point noise, whereas WorldMirror~3 preserves sharp walls and room furnishings.
More comparisons are provided in the \textbf{Supplementary Material}.
\section{Conclusion}
\label{sec:conclusion}

We presented \textbf{WorldMirror~3}, a scalable feed-forward 3D reconstruction model from sparse inputs to $2{,}000+$ views.
Guided by how 3D geometry emerges across network depth, WorldMirror~3 pairs early register attention for coarse context exchange with intermediate global attention for correspondence matching and deep geometry-aware 3D sparse attention over Hilbert-sorted windows, making patch-to-patch attention linear in the number of views.
Combined with a streamlined single-depth DPT head, frozen-teacher distillation with supervised anchoring on $2.2\mathrm{M}$ unlabeled videos, and $320$-view training with sequence and context parallelism, a single model achieves state-of-the-art accuracy across static and dynamic scenes, varied resolutions, optional camera priors, and zero-shot $360^{\circ}$ panoramas.

\vspace{+1mm}
\noindent\textbf{Limitation.}
To support unordered multi-view inputs, WorldMirror~3 omits temporal ordering cues in its bidirectional attention by default.
In extremely long sequences with highly similar frames---such as autonomous driving scenes where future and past frames look alike---appearance-only matching can yield false correspondences; incorporating optional temporal cues is a promising direction for future work.

{
    \small
    \bibliographystyle{ieeenat_fullname}
    \bibliography{main}
}

\clearpage
\makeatletter
\@ifundefined{issupplementarystandalone}{%
    \let\Hy@backout\@gobble
}{}
\@ifundefined{isarxivsinglepdf}{%
    \setcounter{page}{1}%
}{}
\makeatother
\setcounter{section}{0}
\renewcommand{\thesection}{\Alph{section}}
\providecommand{\theHsection}{\Alph{section}}
\renewcommand{\theHsection}{supp.\Alph{section}}
\setcounter{equation}{0}
\renewcommand{\theequation}{S\arabic{equation}}
\providecommand{\theHequation}{S\arabic{equation}}
\renewcommand{\theHequation}{supp.eq.\arabic{equation}}
\setcounter{figure}{0}
\renewcommand{\thefigure}{S\arabic{figure}}
\providecommand{\theHfigure}{S\arabic{figure}}
\renewcommand{\theHfigure}{supp.\arabic{figure}}
\setcounter{table}{0}
\renewcommand{\thetable}{S\arabic{table}}
\providecommand{\theHtable}{S\arabic{table}}
\renewcommand{\theHtable}{supp.\arabic{table}}
\renewcommand{\dbltopfraction}{0.86}
\renewcommand{\textfraction}{0.08}
\renewcommand{\dblfloatpagefraction}{0.80}
\maketitlesupplementary

In this supplementary file, we present additional method details, protocols, and analyses for \textbf{WorldMirror~3}:
\begin{itemize}[itemsep=0.05em,topsep=0.14em]
    \item \textbf{Section~\ref{sec:supp:arch}}: Architectural specifications, camera-prior conditioning, readout heads, and 3D Hilbert windowing.
    \item \textbf{Section~\ref{sec:supp_sup_loss}}: Supervised training objectives covering multi-layer camera, dense depth, and routing-probe losses.
    \item \textbf{Section~\ref{sec:supp:semi}}: Frozen-teacher self-distillation with shared-view and cross-view correspondence losses.
    \item \textbf{Section~\ref{sec:supp:training}}: Optimization settings for the three-stage curriculum and sampling weights across all $57$ datasets.
    \item \textbf{Section~\ref{sec:supp:probing}}: Layer-wise probing protocol, metric definitions, and full-benchmark verification for \cref{fig:probing}.
\ifdefined\isarxivsinglepdf\else
    \item \textbf{Section~\ref{sec:supp:arch_ablation}}: Extended cross-frame attention ablations on early global layers and deep 3D sparse schedules.
\fi
    \item \textbf{Section~\ref{sec:supp:benchmarks}}: SpatialBench evaluation protocols, multi-GPU \emph{CP/SP} dense baselines, and zero-shot $360^{\circ}$ panoramas.
    \item \textbf{Section~\ref{sec:supp_static_dynamic}}: Static and dynamic scene breakdowns on SpatialBench across \emph{Sparse}, \emph{Medium}, and \emph{Dense} regimes.
    \item \textbf{Section~\ref{sec:supp_qual}}: Additional uncalibrated qualitative comparisons on indoor walkthroughs and outdoor trajectories.
\end{itemize}

% Supplementary material: Section A -- Architecture Details.
% Included by sec/X_suppl.tex.

\section{Architecture Details}
\label{sec:supp:arch}

We detail the architectural components introduced in \cref{sec:method:prelim,sec:method:allocation,sec:method:sparse} of the main paper, as summarized in \cref{tab:supp:arch_specs}.
WorldMirror~3 ($1.15\mathrm{B}$ parameters) pairs a DINOv3 ViT-L/16 encoder~\cite{simeoni2025dinov3} ($C=1024$, $16$ heads, $2\text{D}$ RoPE) and $M=19$ special tokens per view with an $L=24$-block alternating backbone ($\ell\in\{0,\dots,23\}$) under a $7\text{R}+10\text{G}+7\text{S}$ cross-frame schedule.

\vspace{+1mm}
\noindent\textbf{Camera-Prior Conditioning.}
Many real captures provide only partial calibration, such as known intrinsics without poses or noisy odometry without field-of-view priors.
To accept any subset of priors at a fixed sequence length, each view reserves two dedicated prior slots beside its camera and register tokens, avoiding the variable-length token dropping of WorldMirror~\cite{liu2025worldmirror}.
For extrinsics, available poses are expressed relative to view~$1$ (\cref{sec:method:prelim}), normalized into a unit cube by their 5th--95th camera-center percentile span (clamped below at $10^{-4}$), and projected by a two-layer SiLU MLP.
For intrinsics, pinhole parameters $(f_x/w, f_y/h, c_x/w, c_y/h)$ normalized by image size $(w,h)$ are projected by a second MLP, while any missing prior is filled with a learned null embedding (distinct for view~$1$ and views $i>1$).
During training, intrinsics and extrinsics priors are supplied independently with probability $0.3$; at inference, all benchmarks run without priors unless noted (\cref{tab:prior_config}).

\begin{table}[!t]
\centering
\caption{\textbf{Architectural specifications of WorldMirror~3.}}
\label{tab:supp:arch_specs}
\resizebox{\columnwidth}{!}{%
\renewcommand{\arraystretch}{1.06}
\setlength{\tabcolsep}{5.0pt}
\begin{tabular}{l l}
\toprule
\textbf{Module} & \textbf{Specification} \\
\midrule
Patch encoder & DINOv3 ViT-L/16 ($C{=}1024$, $16$ heads, $2\text{D}$ RoPE) \\
Special tokens ($M{=}19$) & $1$ camera + $16$ registers + $2$ prior slots \\
Alternating backbone & $L{=}24$ frame / cross-frame blocks \\
Register attention ($7\text{R}$) & $\ell\in\{0,2,3,5,6,8,9\}$ \\
Global attention ($10\text{G}$) & $\ell\in\{1,4,7,10,\dots,16\}$ \\
3D sparse attention ($7\text{S}$) & $\ell\in\{17,\dots,23\}$ ($W{:}\,4096{\to}2048$) \\
Shared camera head & $4$-block self-attn + MLP $\to\bg_i{=}(\bt_i,\bq_i,\bbf_i)$ \\
Final DPT depth head & Multi-scale fusion from $\ell\in\{4,11,17,23\}$ \\
Intermediate patch probes & Lightweight MLP at $\ell\in\{16,20\}$ \\
3D Hilbert quantization & $2$nd--$98$th pct.\ box, $16$-bit, axis swap \\
\bottomrule
\end{tabular}%
}
\vspace{-2mm}
\end{table}

\vspace{+1mm}
\noindent\textbf{Single-Pass Camera Head.}
At each readout layer we concatenate frame- and cross-frame features into a $2C=2048$-D descriptor~\cite{wang2025vggt,liu2025worldmirror}.
Instead of iterative pose refinement~\cite{wang2025vggt}, a single-pass camera head predicts world-to-camera parameters $\bg_i=(\bt_i,\bq_i,\bbf_i)$ for all views simultaneously through four position-agnostic self-attention blocks and a two-layer MLP.
Because it operates solely on compact special tokens, exactly the same weights are shared across $\ell\in\{16,20,23\}$.

\vspace{+1mm}
\noindent\textbf{Dense DPT Head and Patch Probes.}
At the final layer ($\ell=23$), a DPT head~\cite{ranftl2021vision} fuses multi-scale patch features from $\ell\in\{4,11,17,23\}$ to predict full-resolution depth and confidence; separate point-map and tracking heads are omitted, as unprojecting the depth with predicted cameras already yields cleaner point clouds~\cite{vggtomega2026}.
At the routing layers ($\ell\in\{16,20\}$), where only coarse patch depths are needed, a lightweight two-layer MLP probe (conditioned on normalized $2\text{D}$ patch coordinates) predicts $1/16$-resolution depth and confidence directly without feature pyramids.

\vspace{+1mm}
\noindent\textbf{Outlier-Robust 3D Hilbert Windowing.}
At $\ell\in\{16,20\}$, patch centers are lifted into world points $\{\bp_{ij}\}$ (\cref{eq:lift}) under stop-gradient, so discrete sorting will never inject noisy gradients into earlier layers.
To prevent sky or distant depth outliers from squashing foreground geometry, $\{\bp_{ij}\}$ are clipped per scene to their 2nd--98th percentile box, normalized into $[0,1]^3$, and serialized onto a $16$-bit Hilbert curve~\cite{wu2024ptv3}.
Consecutive sparse layers ($\ell=17,\dots,23$) alternate $(x,y,z)$ and $(y,x,z)$ primary axes with random sign flips, and tighten the window size from $W=4096$ to $W=2048$ tokens after the layer-$20$ refresh.
When $NP\le W$ ($N$ views, $P$ patches/view), all patches fall into a single window; otherwise, any trailing partial window is padded with masked dummy tokens for batched FlashAttention-2~\cite{dao2023flashattention2}.

\section{Supervised Training Objectives}
\label{sec:supp_sup_loss}

Complementing \cref{sec:method:training} (\cref{eq:sup_loss}) in the main paper, $\mathcal L_{\mathrm{sup}}$ combines multi-layer camera, dense geometry, and intermediate patch-probe supervision on labeled scenes, as summarized in \cref{tab:supp:sup_weights}.

\vspace{+1mm}
\noindent\textbf{Multi-Layer Camera Supervision.}
Because pose errors at intermediate layers directly distort 3D Hilbert windowing, we supervise cameras at both the final layer ($\ell=23$) and the two routing layers ($\ell\in\{16,20\}$).
Specifically, $\mathcal L_{\mathrm{cam}}=\mathcal L_{\mathrm{cam}}^{23}+0.5\cdot\tfrac{1}{2}(\mathcal L_{\mathrm{cam}}^{16}+\mathcal L_{\mathrm{cam}}^{20})$ combines the final-layer loss with half the routing-layer mean (scaled overall by $\lambda_{\mathrm{cam}}=5.0$); each $\mathcal L_{\mathrm{cam}}^{\ell}$ sums view-averaged $\ell_1$ errors on world-to-camera translation $\bt_i$ ($1.0$), unit quaternion $\bq_i$ ($1.0$), and field of view $\bbf_i$ ($0.5$).

\begin{table}[!t]
\centering
\caption{\textbf{Supervised loss terms and default weights} used in $\mathcal L_{\mathrm{sup}}$ (\cref{eq:sup_loss}).}
\label{tab:supp:sup_weights}
\resizebox{\columnwidth}{!}{%
\renewcommand{\arraystretch}{1.05}
\setlength{\tabcolsep}{4.5pt}
\begin{tabular}{l l c}
\toprule
\textbf{Term} & \textbf{What it supervises} & \textbf{Weight} \\
\midrule
$\mathcal L_{\mathrm{cam}}$ & $\mathcal L_{\mathrm{cam}}^{23}+0.5\cdot\tfrac{1}{2}(\mathcal L_{\mathrm{cam}}^{16}+\mathcal L_{\mathrm{cam}}^{20})$ & $5.0$ \\
\quad -- translation / quaternion & $\ell_1$ on $\bt_i$, $\bq_i$ (per layer $\ell$) & $1.0 / 1.0$ \\
\quad -- field of view (FoV) & $\ell_1$ on $\bbf_i$ (per layer $\ell$) & $0.5$ \\
$\mathcal L_{\mathrm{depth}}$ & Conf.-weighted depth + gradients + normals + 3D & $1.0$ \\
$\sum_{\ell\in\{16,20\}}\mathcal L_{\mathrm{depth}}^{\ell}$ & Same losses on $1/16$ probes at $\ell\in\{16,20\}$ & $0.5$ (each) \\
\bottomrule
\end{tabular}%
}
\vspace{-2mm}
\end{table}

\vspace{+1mm}
\noindent\textbf{Dense Depth and Patch Probes.}
Following~\cite{wang2025vggt}, $\mathcal L_{\mathrm{depth}}$ combines aleatoric confidence-weighted depth regression ($\gamma=1.0$, $\alpha=0.2$, $98\%$ error quantile) and multi-scale gradient losses with surface-normal consistency and unprojected 3D point-cloud losses (all unit-weighted).
At $\ell\in\{16,20\}$, $\mathcal L_{\mathrm{depth}}^{\ell}$ applies the same objective at $1/16$ patch resolution against area-downsampled ground-truth depth, summed over both routing layers with $\lambda_{\mathrm{aux}}=0.5$ per layer (\cref{eq:sup_loss}) to keep Hilbert routing geometrically accurate.

\section{Semi-Supervised Self-Distillation}
\label{sec:supp:semi}

Expanding \cref{sec:semi_supervised} in the main paper, Stage~2 performs asymmetric-context self-distillation on unlabeled video clips resized to width $512$ (with $16$-px-aligned heights preserving native aspect ratios).

\vspace{+1mm}
\noindent\textbf{Asymmetric Teacher--Student Setup.}
Given an unlabeled clip $\mathcal I=(I_i)_{i\in\mathcal V}$, a \emph{frozen} Stage-1 teacher observes all $|\mathcal V|=64$ frames while the student observes only a sparse subset $\mathcal S\subsetneq\mathcal V$ ($|\mathcal S|\le 12$, sampled via $30\%$ uniform stride and $70\%$ random selection), leaving $\mathcal E=\mathcal V\setminus\mathcal S$ as teacher-only views.
Denote by $\operatorname{sg}[\cdot]$ the stop-gradient operation, the shared camera and DPT heads decode final-layer ($\ell=23$) predictions as follows:
\begin{equation}
  \widehat{\mathcal G}^{\mathrm T}=\operatorname{sg}\!\big[\{(\hat\bg^{\mathrm T}_i,\hat D^{\mathrm T}_i,\hat C^{\mathrm T}_i)\}_{i\in\mathcal V}\big],\quad
  \widehat{\mathcal G}^{\mathrm S}=\{(\hat\bg^{\mathrm S}_i,\hat D^{\mathrm S}_i,\hat C^{\mathrm S}_i)\}_{i\in\mathcal S},
  \label{eq:supp:ss_preds}
\end{equation}
comprising cameras, depth maps, and confidence maps.
Freezing the teacher keeps dense-view pseudo-labels stable~\cite{huang2026self,zhao2026self} and avoids the coupled drift of online EMA teachers observed in our $25\mathrm{K}$-step ablation (see \cref{tab:mirror3:main,fig:mirror3:training} in the main paper).

% Float dataset mixture table so it lands cleanly on Page 3
\begin{table*}[!tp]
\caption{\textbf{Labeled training data mixture across all $57$ datasets}, listed in alphabetical order with normalized sampling weights (\%) in Stage~1, Stage~2 (supervised branch $\mathcal L_{\mathrm{sup}}$), and Stage~3.
The \emph{Style} column records whether each dataset is real or synthetic together with its domain subcategory (street-view, indoor, outdoor, aerial, object, robot arm, game engine, or mixed).
$^{\dag}$ marks internally rendered datasets without a published reference (\emph{BlenderObject}, \emph{UE-Long}, and \emph{UE-Random}).
$^{\ddagger}$ marks auxiliary single-view depth datasets, which enter the unified multi-view pipeline as $N{=}1$ batches in Stage~1 only.
In Stage~2, labeled batches are paired with unlabeled $64$-frame video clips from $\mathcal D_{\mathrm u}$ ($2.2\mathrm{M}$ clips; see \cref{sec:supp:training}).}
\label{tab:supp:datasets}
\centering
\footnotesize
\renewcommand{\arraystretch}{0.88}
\setlength{\tabcolsep}{4pt}
\begin{tabular*}{\textwidth}{@{\extracolsep{\fill}}llccc@{}}
\toprule
\textbf{Source} & \textbf{Style} & \textbf{Stage~1 (\%)} & \textbf{Stage~2 (\%)} & \textbf{Stage~3 (\%)} \\
\midrule
3D Ken Burns~\cite{niklaus2019kenburns}$^{\ddagger}$ & Synthetic / mixed & 0.48 & --- & --- \\
A2D2~\cite{geyer2020a2d2} & Real / street-view & 0.38 & 0.39 & 0.96 \\
Aria Digital Twin~\cite{pan2023adt} & Real / indoor & 2.46 & 2.51 & 0.68 \\
Aria Synthetic Env.~\cite{avetisyan2024scenescript} & Synthetic / indoor & 4.83 & 4.92 & 0.54 \\
BEDLAM~\cite{black2023bedlam} & Synthetic / game engine & 0.35 & 0.36 & 0.04 \\
BEHAVIOR-1K~\cite{li2023behavior1k} & Synthetic / indoor & 0.97 & 0.99 & 0.27 \\
BlendedMVS~\cite{yao2020blendedmvs} & Real / aerial & 1.31 & 1.34 & 0.15 \\
BlenderObject$^{\dag}$ & Synthetic / object & 2.63 & 2.68 & 0.30 \\
CARD~\cite{Elazab_2026_CVPR} & Real / street-view & 0.91 & 0.93 & 2.30 \\
CO3Dv2~\cite{reizenstein2021co3d} & Real / object & 2.63 & 2.68 & 0.30 \\
DDAD~\cite{guizilini2020ddad} & Real / street-view & 0.23 & 0.24 & 0.59 \\
DL3DV~\cite{ling2024dl3dv} & Real / mixed & 1.89 & 1.93 & 4.79 \\
DROID~\cite{khazatsky2024droid} & Real / robot arm & 1.43 & 1.46 & 0.40 \\
DSEC~\cite{gehrig2021dsec} & Real / street-view & 0.31 & 0.32 & 0.78 \\
EDEN~\cite{le2021eden}$^{\ddagger}$ & Synthetic / outdoor & 0.48 & --- & --- \\
GauUScene~\cite{xiong2024gauuscene} & Real / aerial & 0.08 & 0.08 & 0.01 \\
GTA-SfM~\cite{wang2020gtasfm} & Synthetic / aerial & 4.16 & 4.24 & 0.47 \\
Habitat~\cite{savva2019habitat} & Real / indoor & 1.21 & 1.23 & 0.33 \\
Holo360D~\cite{ou2026holo360d} & Real / mixed & 0.48 & 0.49 & 0.05 \\
HyperSim~\cite{roberts2021hypersim} & Synthetic / indoor & 4.10 & 4.18 & 1.13 \\
KITScenes~\cite{schwarzkopf2026kitscenes} & Real / street-view & 2.75 & 2.81 & 6.98 \\
KITTI-360~\cite{liao2022kitti360} & Real / street-view & 0.10 & 0.10 & 0.25 \\
MapFree~\cite{arnold2022mapfree} & Real / outdoor & 1.61 & 1.64 & 4.07 \\
MatrixCity~\cite{li2023matrixcity} & Synthetic / aerial & 3.41 & 3.47 & 8.63 \\
MegaDepth~\cite{li2018megadepth} & Real / outdoor & 0.96 & 0.98 & 0.11 \\
MegaDepthX~\cite{li2026longtail} & Real / outdoor & 1.13 & 1.16 & 0.13 \\
MidAir~\cite{fonder2019midair} & Synthetic / aerial & 3.73 & 3.81 & 9.46 \\
Mill 19~\cite{turki2022meganerf} & Real / aerial & 0.08 & 0.08 & 0.20 \\
MP3D~\cite{chang2017matterport3d} & Real / indoor & 0.56 & 0.57 & 0.15 \\
MVS-Synth~\cite{huang2018deepmvs} & Synthetic / game engine & 4.83 & 4.92 & 0.54 \\
OmniGame~\cite{zhou2025omniworld} & Synthetic / game engine & 4.68 & 4.77 & 0.53 \\
OmniObject3D~\cite{wu2023omniobject3d} & Real / object & 2.63 & 2.68 & 0.30 \\
PandaSet~\cite{xiao2021pandaset} & Real / street-view & 1.93 & 1.96 & 4.88 \\
PointOdyssey~\cite{zheng2023pointodyssey} & Synthetic / game engine & 0.25 & 0.25 & 0.03 \\
PVDepth~\cite{song2026pvdepth} & Synthetic / street-view & 0.10 & 0.10 & 0.25 \\
Rawmantic~\cite{rawmantic2026data} & Synthetic / mixed & 1.94 & 1.98 & 4.91 \\
SAIL-VOS~\cite{hu2021sailvos} & Synthetic / game engine & 1.97 & 2.00 & 0.22 \\
ScanNet~\cite{dai2017scannet} & Real / indoor & 1.01 & 1.03 & 0.28 \\
ScanNet++ (DSLR)~\cite{yeshwanth2023scannetpp} & Real / indoor & 1.69 & 1.72 & 0.47 \\
ScanNet++ (DSLR+iPhone)~\cite{yeshwanth2023scannetpp} & Real / indoor & 1.43 & 1.46 & 0.40 \\
SceneNet~\cite{mccormac2017scenenetrgbd} & Synthetic / indoor & 1.21 & 1.23 & 0.33 \\
Spring~\cite{mehl2023spring} & Synthetic / game engine & 0.40 & 0.40 & 0.04 \\
SynScapes~\cite{wrenninge2018synscapes}$^{\ddagger}$ & Synthetic / street-view & 0.48 & --- & --- \\
TartanAir~\cite{wang2020tartanair} & Synthetic / mixed & 2.56 & 2.61 & 6.49 \\
TartanAir v2~\cite{wang2020tartanair} & Synthetic / mixed & 3.01 & 3.07 & 7.64 \\
TartanGround~\cite{patel2025tartanground} & Synthetic / mixed & 3.01 & 3.07 & 7.64 \\
Taskonomy~\cite{zamir2018taskonomy} & Real / indoor & 1.69 & 1.72 & 0.47 \\
UAVScenes~\cite{wang2025uavscenes} & Real / aerial & 0.08 & 0.08 & 0.20 \\
UE-Long$^{\dag}$ & Synthetic / mixed & 4.65 & 4.75 & 11.79 \\
UE-Random$^{\dag}$ & Synthetic / mixed & 3.10 & 3.16 & 0.35 \\
UnReal4K~\cite{tosi2021smdnets} & Synthetic / mixed & 0.74 & 0.75 & 0.08 \\
UrbanScene3D~\cite{lin2022urbanscene3d} & Real / aerial & 0.09 & 0.09 & 0.22 \\
UrbanSyn~\cite{gomez2023urbansyn}$^{\ddagger}$ & Synthetic / street-view & 0.48 & --- & --- \\
Virtual KITTI 2~\cite{cabon2020virtualkitti2} & Synthetic / street-view & 4.67 & 4.76 & 0.52 \\
Waymo Open (v2)~\cite{sun2020waymo} & Real / street-view & 2.75 & 2.81 & 6.98 \\
WildRGB-D~\cite{xia2024wildrgbd} & Real / object & 2.63 & 2.68 & 0.30 \\
Xperience~\cite{xperience_10m} & Real / robot arm & 0.36 & 0.36 & 0.10 \\
\bottomrule
\end{tabular*}
\end{table*}

% Place Table S5 here (read on Page 2 after Table S4) so Table S4 occupies Page 3
% and Table S5 lands cleanly at the top of Page 4, on the same page as Sec. E.
\ifdefined\isarxivsinglepdf\else
\begin{table*}[!t]
\centering
\caption{\textbf{Extended cross-frame attention allocation ablations on SpatialBench (\emph{Medium}, $129$ scenes).}
Expanding \cref{tab:ablation_arch}(a), we report stage-wise cross-frame schedules ($\text{R}$: Register, $\text{G}$: Global, $\text{S}$: 3D Sparse Attention) alongside two additional Register-substitution variants ($10\text{R}+7\text{G}+7\text{S}$ and $14\text{R}+10\text{G}+0\text{S}$), all trained for $100\mathrm{K}$ steps. Best and second-best results are marked with \colorbox{bestblue}{\textbf{bold}} and \colorbox{secondblue}{\underline{underline}}.}
\label{tab:supp:attn_alloc}
\resizebox{0.92\textwidth}{!}{%
\renewcommand{\arraystretch}{1.05}
\setlength{\tabcolsep}{5.8pt}
\begin{tabular}{l ccc cc cc c}
\toprule
& \multicolumn{3}{c}{\textbf{Stage-Wise Cross-Frame Schedule}}
& \multicolumn{2}{c}{\textbf{Depth}}
& \multicolumn{2}{c}{\textbf{Pose \& Trajectory}}
& \textbf{3D Pts.} \\
\cmidrule(lr){2-4} \cmidrule(lr){5-6} \cmidrule(lr){7-8} \cmidrule(lr){9-9}
\textbf{Configuration}
& Early ($\ell{=}0\text{--}9$) & Mid ($\ell{=}10\text{--}16$) & Deep ($\ell{=}17\text{--}23$)
& AbsRel$\downarrow$ & $\delta_{1.25}\uparrow$
& AUC@30$^{\circ}\uparrow$ & ATE$\downarrow$
& F-Score$\uparrow$ \\
\midrule
All Global ($24\text{G}$)
& $10\text{G}$ & $7\text{G}$ & $7\text{G}$
& \cellcolor{bestblue}\textbf{0.0734} & \cellcolor{bestblue}\textbf{0.9412} & \cellcolor{secondblue}\underline{0.7955} & \cellcolor{secondblue}\underline{0.5596} & \cellcolor{secondblue}\underline{0.7028} \\
$7\text{R}+17\text{G}$ (Deep Global, w/o 3D Sparse)
& $7\text{R}+3\text{G}$ & $7\text{G}$ & $7\text{G}$
& 0.0739 & 0.9404 & 0.7951 & 0.5612 & 0.7026 \\
$7\text{R}+10\text{G}+7\text{S}$ (w/o Cam.\ in Reg.)
& $7\text{R}_{\text{no-cam}}+3\text{G}$ & $7\text{G}$ & $7\text{S}$
& 0.0751 & 0.9388 & 0.7918 & 0.5710 & 0.7004 \\
\midrule
$10\text{R}+7\text{G}+7\text{S}$ (All Early Reg., w/o Early Global)
& $10\text{R}$ & $7\text{G}$ & $7\text{S}$
& 0.0758 & 0.9406 & 0.7939 & 0.6273 & 0.6848 \\
$14\text{R}+10\text{G}+0\text{S}$ (Deep Reg., w/o 3D Sparse)
& $7\text{R}+3\text{G}$ & $7\text{G}$ & $7\text{R}$
& 0.0809 & 0.9346 & 0.7616 & 0.6434 & 0.6610 \\
\midrule
\textbf{WorldMirror~3 ($7\text{R}+10\text{G}+7\text{S}$, Ours)}
& $7\text{R}+3\text{G}$ & $7\text{G}$ & $7\text{S}$
& \cellcolor{secondblue}\underline{0.0736} & \cellcolor{secondblue}\underline{0.9409} & \cellcolor{bestblue}\textbf{0.7987} & \cellcolor{bestblue}\textbf{0.5460} & \cellcolor{bestblue}\textbf{0.7063} \\
\bottomrule
\end{tabular}%
}
\vspace{-2.5mm}
\end{table*}
\fi

\vspace{+1mm}
\noindent\textbf{Shared-View Reconstruction.}
Let $\Pi_{\mathcal S}(\widehat{\mathcal G}^{\mathrm T})$ restrict teacher predictions to $\mathcal S$ and align their coordinate frame and metric scale to the student predictions on $\mathcal S$ via $\mathrm{Sim}(3)$ and median-scale normalization.
A smooth confidence gate $\mathbf m_{\mathcal S}=\sigma(\gamma_{\mathrm{conf}}(\hat C^{\mathrm T}_{\mathcal S}-c_0))$ with $(c_0,\gamma_{\mathrm{conf}})=(0.8, 8.0)$ downweights sky, specularities, and moving foregrounds before applying the shared-view reconstruction loss:
\begin{equation}
  \mathcal L_{\mathrm{rec}}=\ell_{\mathrm{rec}}\!\left(\widehat{\mathcal G}^{\mathrm S},\,\Pi_{\mathcal S}(\widehat{\mathcal G}^{\mathrm T});\,\mathbf m_{\mathcal S}\right),
  \label{eq:supp:ss_rec}
\end{equation}
which mirrors the supervised $\ell_1$ camera loss (weight $5.0$) and confidence-gated depth and gradient terms (weight $1.0$).

\vspace{+1mm}
\noindent\textbf{Unseen-View Correspondence Distillation.}
Supervising $\mathcal S$ alone cannot transfer wide-baseline constraints from teacher-only views $\mathcal E$.
For up to $64$ view pairs $(i,k)\in\mathcal S\times\mathcal E$ and $64$ query patch centers $p$ per pair, we unproject $p$ from view $i$ into view $k$ using teacher geometry to obtain projected pixel $\hat{\boldsymbol u}_{i\to k}(p)$ and depth $z_{i\to k}(p)$, and test forward--backward depth consistency ($\delta_{\mathrm{rel}}=0.03$):
\begin{equation}
  \frac{\big|z_{i\to k}(p)-\hat D^{\mathrm T}_{k}(\hat{\boldsymbol{u}}_{i\to k}(p))\big|}{\hat D^{\mathrm T}_{k}(\hat{\boldsymbol{u}}_{i\to k}(p))}\le \delta_{\mathrm{rel}}.
  \label{eq:supp:depth_consist}
\end{equation}
Visible queries ($r\in\mathcal Q$) form a $2\text{D}$ Gaussian target $\mathbf q_r$ ($\sigma=0.5$ patches) over the $P$ patches of view $k$ with zero dustbin mass, $\mathbf y_r=(\operatorname{sg}[\mathbf q_r],\,0)\in\Delta^{P}$, whereas out-of-frustum or occluded queries ($r\in\mathcal B$) map to the one-hot dustbin target $\mathbf y_r=\mathbf e_{\varnothing}\in\Delta^{P}$.
On the feature side, a linear head projects and $\ell_2$-normalizes the final-layer \emph{patch tokens} $\bx^{\mathrm S}_i,\bx^{\mathrm T}_k\in\R^{P\times C}$ (excluding the $M=19$ special tokens), appends a learnable dustbin logit (initialized to $3.5$), and applies a softmax ($\tau=0.5$) to predict $\hat{\mathbf y}_r\in\Delta^{P}$.
We then minimize the occlusion-weighted forward KL divergence:
\begin{equation}
  \mathcal L_{\mathrm{corr}}=\frac{\sum_{r}w_r\,D_{\mathrm{KL}}(\mathbf y_r\,\|\,\hat{\mathbf y}_r)}{\sum_{r}w_r},
  \label{eq:supp:ss_kl}
\end{equation}
with $w_r=1$ for $r\in\mathcal Q$ and $w_{\varnothing}=0.3$ for $r\in\mathcal B$.
Stage~2 optimizes $\mathcal L=\mathcal L_{\mathrm{sup}}+\mathbb E_{\mathcal I,\mathcal S}[\mathcal L_{\mathrm{rec}}+\lambda_{\mathrm{corr}}\mathcal L_{\mathrm{corr}}]$ (\cref{eq:ss_total} in main paper) with $\lambda_{\mathrm{corr}}=0.005$ ($250$-step linear warmup), and discards the correspondence head at inference.

\section{Three-Stage Curriculum and Datasets}
\label{sec:supp:training}

\noindent\textbf{Optimization and Three-Stage Hyperparameters.}
Complementing \cref{sec:method:training,sec:exp:setup} in the main paper, all three stages are trained on $64$ NVIDIA H20 GPUs in \texttt{bfloat16} with Hybrid-Shard FSDP, QK-Norm, gradient clipping at $1.0$, and random pinhole crops over aspect ratios $[0.5, 2.0]$.
We use AdamW ($\beta_1=0.9$; $\beta_2=0.999$ in Stages~1--2, $0.95$ in Stage~3) with cosine decay; camera intrinsics and extrinsics priors are supplied independently with probability $0.3$ on labeled scenes and omitted on unlabeled clips:
\begin{itemize}[itemsep=0.06em,topsep=0.14em,leftmargin=1.35em]
  \item \textbf{Stage~1 ($150\mathrm{K}$ steps):} Pretrains on all $57$ labeled datasets across $1\le N\le 64$ views at $[100\mathrm{K}, 300\mathrm{K}]$ pixels/view ($40\mathrm{K}$ tokens/GPU) with $\mathcal L_{\mathrm{sup}}$. Because intermediate routing predictions ($\ell\in\{16,20\}$) are initially inaccurate, the deep layers ($\ell=17\text{--}23$) retain Global Attention ($7\text{R}+17\text{G}$) for the first $100\mathrm{K}$ steps before switching to 3D Sparse Attention ($7\text{R}+10\text{G}+7\text{S}$) for the final $50\mathrm{K}$ steps. Uses a $5\mathrm{K}$-step warmup, weight decay $0.02$, and peak learning rates of $1.0\times 10^{-4}$ (backbone, DPT head, probes) and $5.0\times 10^{-5}$ (DINOv3 encoder, camera head).
  \item \textbf{Stage~2 ($50\mathrm{K}$ steps):} Alternates labeled batches ($40\mathrm{K}$ tokens/GPU) and unlabeled self-distillation clips ($|\mathcal V|=64\to|\mathcal S|\le 12$) at a $1{:}1$ ratio (\cref{eq:ss_total}). Uses a $2\mathrm{K}$-step warmup, weight decay $0.05$, and conservative peak learning rates in $[2.0, 5.0]\times 10^{-6}$.
  \item \textbf{Stage~3 ($50\mathrm{K}$ steps):} Extends context to $24\le N\le 320$ views at $[65\mathrm{K}, 500\mathrm{K}]$ pixels/view via $8$-way sequence/context parallelism and $4$-way FSDP ($140\mathrm{K}\text{--}160\mathrm{K}$ tokens/group) with $32$-frame chunked DPT supervision. Uses a $5\mathrm{K}$-step warmup, weight decay $0.02$, and peak learning rates of $2.0\times 10^{-6}$ (backbone/depth) and $4.0\times 10^{-7}$ (encoder/camera).
\end{itemize}

\vspace{+1mm}
\noindent\textbf{Training Data Mixture.}
\Cref{tab:supp:datasets} lists all $57$ labeled datasets referenced in \cref{sec:method:training} in the main paper ($62.2\text{--}63.2\%$ synthetic, $36.8\text{--}37.8\%$ real; counting ScanNet++ DSLR / DSLR+iPhone and TartanAir v1/v2 separately), comprising $53$ multi-view collections plus $4$ auxiliary single-view depth datasets ($^{\ddagger}$, fed as $N{=}1$ batches in Stage~1 only).
All datasets that also appear in downstream benchmarks strictly follow official train/test partitions with zero scene-level overlap against evaluation scenes.

\section{Layer-Wise Probing Analysis}
\label{sec:supp:probing}

\noindent\textbf{Probing Setup and Data.}
Complementing \cref{sec:method:allocation,fig:probing} in the main paper, we freeze VGGT~\cite{wang2025vggt} ($24$ layers, $16$ heads) and train $10\mathrm{K}$-step camera and depth probes at each layer $\ell\in\{0,\dots,23\}$.
Correspondence similarity (\cref{fig:probing}a) is the per-head cosine similarity of depth-matched non-occluded patch tokens, and $\mathrm{RAcc}@5^{\circ}$ (\cref{fig:probing}b) is the view-pair fraction with rotation error $<5^{\circ}$.
\Cref{fig:probing} uses held-out wide-baseline DTU captures (\texttt{scan23} in \cref{fig:probing}c), where clean rigid geometry lets deep pose saturate ($99.5\%$ $\mathrm{AUC}@30^{\circ}$, $100.0\%$ $\mathrm{RAcc}@5^{\circ}$ at $\ell=23$).

\noindent\textbf{Near-Zero Early Pose and Full-Benchmark Trends.}
In $\ell=0\text{--}9$, cross-view correspondences have not yet formed, so probes default to near-identity rotations ($\Delta\hat{\mathbf R}_{ij}\approx\mathbf I$).
Wide-baseline captures like DTU rotate substantially between frames, giving near-$0\%$ accuracy ($1.4\%$ $\mathrm{AUC}@30^{\circ}$, $2.4\%$ $\mathrm{RAcc}@5^{\circ}$ over $57$ static scenes at $\ell=0$), whereas driving or fixed-camera dynamic clips often rotate $<5^{\circ}$, yielding a nonzero floor despite drift.
All $129$ SpatialBench (\emph{Medium}) scenes ($17$ datasets) follow three stages:
\begin{itemize}[leftmargin=1.15em,itemsep=0.01em,topsep=0.04em]
  \item \textbf{Early ($\ell=0\text{--}9$):} Flat baseline ($\mathrm{AUC}@30^{\circ}\in[4.8\%,7.6\%]$, $\mathrm{RAcc}@5^{\circ}\in[15.1\%,16.0\%]$, $\mathrm{ATE}\approx 7.5\,\mathrm{m}$).
  \item \textbf{Intermediate ($\ell=10\text{--}16$):} Global layout emerges ($\mathrm{AUC}@30^{\circ}\to 49.7\%$; $\delta_{1.25}: 70.0\text{--}76.8\%\to 86.3\%$, $98.7\%$ of final).
  \item \textbf{Deep ($\ell=17\text{--}23$):} Coarse depth saturates ($86.3\%\to 87.4\%$) while fine pose sharpens ($\mathrm{AUC}@30^{\circ}\to 68.9\%$, $\mathrm{AUC}@5^{\circ}: 10.3\%\to 43.1\%$, $\mathrm{ATE}: 1.83\to 0.71\,\mathrm{m}$; VGGT: $0.687$/$0.727\,\mathrm{m}$ in \cref{tab:sb_combined}).
\end{itemize}

\ifdefined\isarxivsinglepdf\else
\section{Additional Attention Allocation Ablations}
\label{sec:supp:arch_ablation}

Extending \cref{tab:ablation_arch}(a) in the main paper, \cref{tab:supp:attn_alloc} evaluates two additional $100\mathrm{K}$-step schedules on SpatialBench (\emph{Medium}, $129$ scenes) under identical data and compute budgets, testing whether Register Attention can also replace the interleaved early global layers or the deep 3D sparse layers.

\vspace{+1mm}
\noindent\textbf{All-Early Register Schedule ($10\text{R}+7\text{G}+7\text{S}$).}
Replacing all ten early layers ($\ell=0\text{--}9$) with Register Attention---removing the global layers at $\ell\in\{1,4,7\}$---retains strong depth inliers and coarse pose ($\delta_{1.25}$: $0.9406$ vs.\ $0.9409$; $\mathrm{AUC}@30^{\circ}$: $0.7939$ vs.\ $0.7987$), confirming that early blocks primarily align view-level context (\cref{fig:probing}).
However, dropping early patch synchronization entirely increases trajectory drift ($\mathrm{ATE}$: $0.5460\to 0.6273$) and lowers surface completeness ($\mathrm{F\text{-}Score}$: $0.7063\to 0.6848$), motivating our interleaved $7\text{R}+3\text{G}$ early stage.

\vspace{+1mm}
\noindent\textbf{Deep Register Schedule ($14\text{R}+10\text{G}+0\text{S}$).}
While replacing deep Global Attention ($7\text{R}+17\text{G}$) with 3D Sparse Attention improves pose, trajectory, and surface quality, replacing those seven deep layers ($\ell=17\text{--}23$) with Register Attention degrades every metric sharply: $\mathrm{AbsRel}$ rises from $0.0736$ to $0.0809$, $\mathrm{AUC}@30^{\circ}$ drops by $3.71$ points ($0.7987\to 0.7616$), $\mathrm{ATE}$ worsens to $0.6434$, and $\mathrm{F\text{-}Score}$ falls by $4.53$ points ($0.7063\to 0.6610$).
Together, these two ablations validate our stage-aligned design: compact token exchange largely suffices in early layers, whereas deep geometric refinement requires direct patch-to-patch attention within local 3D neighborhoods.
\fi

\section{Benchmark Protocols}
\label{sec:supp:benchmarks}

\noindent\textbf{SpatialBench Regime Breakdown.}
Complementing \cref{sec:exp:setup,sec:exp:benchmark} in the main paper, SpatialBench~\cite{peng2026spatialbench} evaluates $546$ scenes ($72{,}540$ frames) across $19$ datasets in four view-density regimes:
\begin{itemize}[itemsep=0.03em,topsep=0.08em]
  \item \emph{Single-Frame:} $179$ scenes / $18$ datasets (incl.\ $50$ LingBot-Depth monocular scenes).
  \item \emph{Sparse ($3\text{--}25$ views):} $129$ scenes / $17$ datasets.
  \item \emph{Medium ($10\text{--}200$ views):} $129$ scenes / $17$ datasets.
  \item \emph{Dense ($100\text{--}1{,}800$ views):} $109$ scenes / $15$ datasets (adds $11$ KITTI-Odometry sequences).
\end{itemize}
WorldMirror~3 is evaluated on all three multi-view regimes ($129{+}129{+}109{=}367$ evaluations).

\vspace{+0.4mm}
\noindent\textbf{Evaluation Metrics and Alignment.}
Following SpatialBench~\cite{peng2026spatialbench}, pairwise camera pose ($\mathrm{AUC}@30^{\circ}$, $\mathrm{AUC}@5^{\circ}$) integrates the fraction of view pairs whose maximum geodesic rotation and translation-direction angular error falls below threshold.
On continuous sequences (\emph{Medium} and \emph{Dense}), global $\mathrm{ATE}$ (m) and consecutive-frame $\mathrm{RPE}_t$ (m) / $\mathrm{RPE}_r$ ($^{\circ}$) are computed after global $\mathrm{Sim}(3)$ (Umeyama) trajectory alignment.
Depth metrics ($\mathrm{AbsRel}$, $\delta_{1.25}$) are evaluated over valid pixels after per-frame median scaling, and 3D surface metrics ($\mathrm{Acc.}$, $\mathrm{Comp.}$, $\mathrm{Overall}$, and $\mathrm{F\text{-}Score}$ at $d_\tau=0.05\,\mathrm{m}$) are computed between TSDF-fused predicted and ground-truth point clouds.

\vspace{+0.4mm}
\noindent\textbf{Multi-GPU \emph{CP/SP} Dense Baselines.}
Dense all-to-all backbones with multi-scale DPT heads (VGGT~\cite{wang2025vggt} and VGGT-$\Omega$~\cite{vggtomega2026}) exceed single-GPU memory on \emph{Dense} sequences.
To provide exact full-sequence references in \cref{tab:sb_dense_cpsp,tab:supp:static,tab:supp:dynamic}, we shard their global attention and head activations across $8$ GPUs via context/sequence parallelism (\emph{CP/SP}), without token pruning or submap stitching.

\vspace{+0.4mm}
\noindent\textbf{Zero-Shot Panoramic $360^{\circ}$ Protocol.}
On Matterport3D~\cite{chang2017matterport3d} (official test), Stanford2D3D~\cite{armeni2017joint}, and PanoCity~\cite{guo2026panovggt} (\cref{tab:pano_comparison} in the main paper), each equirectangular panorama is projected into six cubemap faces ($95^{\circ}$ FOV).
The faces from all panoramas are processed jointly in one forward pass \emph{without} intrinsics or extrinsics priors; known relative face rotations are applied only afterward---identically for every baseline---to reassemble panoramic pose, depth, and 3D points.

\section{Static vs.\ Dynamic Scene Analysis}
\label{sec:supp_static_dynamic}

\noindent\textbf{Subset Definitions.}
\Cref{tab:supp:static,tab:supp:dynamic} split the SpatialBench results of \cref{tab:sb_combined,tab:sb_dense_cpsp}  in the main paper into official static and dynamic subsets:
\begin{itemize}[itemsep=0.03em,topsep=0.08em]
  \item \textbf{Static (\cref{tab:supp:static}):} $57$ Sparse/Medium scenes from 7-Scenes, DTU, ETH3D, HiRoom, NRGBD, ScanNet++, and Tanks and Temples ($45$ with meshes), plus $30$ Dense scenes ($26$ with meshes).
  \item \textbf{Dynamic (\cref{tab:supp:dynamic}):} $72$ Sparse/Medium scenes spanning human motion, driving, egocentric, and robot video, plus $79$ Dense scenes (adds $11$ KITTI-Odometry sequences).
\end{itemize}

\begin{table*}[p]
\centering
\caption{\textbf{Static-scene comparison on SpatialBench across \emph{Sparse}, \emph{Medium}, and \emph{Dense} regimes.}
Following \cref{tab:sb_combined,tab:sb_dense_cpsp}, we report scene-weighted depth, camera pose, and 3D mesh reconstruction averages across all \emph{Static} scenes ($57$ in \emph{Sparse}/\emph{Medium}, $30$ in \emph{Dense}; covering all scenes with ground-truth 3D meshes for $\mathrm{F\text{-}Score}$).
We mark single-GPU \colorbox{bestblue}{\textbf{best}}, \colorbox{secondblue}{\underline{second-best}}, and out-of-memory (\colorbox{oomred}{OOM}); \gcell{gray} rows report multi-GPU \emph{CP/SP} \emph{Dense} baselines for accuracy reference.}
\label{tab:supp:static}
\resizebox{0.91\textwidth}{!}{%
\renewcommand{\arraystretch}{1.01}
\setlength{\tabcolsep}{7.2pt}
\begin{tabular}{l cc ccc ccc}
\toprule
& \multicolumn{2}{c}{\textbf{Sparse}} & \multicolumn{3}{c}{\textbf{Medium}} & \multicolumn{3}{c}{\textbf{Dense}} \\
\cmidrule(lr){2-3} \cmidrule(lr){4-6} \cmidrule(lr){7-9}
\textbf{Method} & AbsRel$\downarrow$ & AUC@30$^{\circ}\uparrow$ & AbsRel$\downarrow$ & AUC@30$^{\circ}\uparrow$ & F-Score$\uparrow$ & AbsRel$\downarrow$ & AUC@30$^{\circ}\uparrow$ & F-Score$\uparrow$ \\
\midrule
\multicolumn{9}{l}{\cellcolor{catgray}\textit{Online, Streaming, and Test-Time Training}} \\
Spann3R~\cite{wang24spann3r} & 0.160 & 0.456 & 0.133 & 0.514 & 0.254 & 0.144 & 0.456 & 0.159 \\
CUT3R~\cite{wang2025continuous} & 0.071 & 0.649 & 0.077 & 0.645 & 0.286 & 0.099 & 0.191 & 0.109 \\
Stream3R~\cite{lan2025stream3r} & 0.039 & 0.753 & 0.137 & 0.544 & 0.323 & \cellcolor{oomred}OOM & \cellcolor{oomred}OOM & \cellcolor{oomred}OOM \\
StreamVGGT~\cite{zhuo2025streaming} & 0.062 & 0.749 & 0.067 & 0.749 & 0.397 & 0.077 & 0.675 & 0.251 \\
TTT3R~\cite{chen2025ttt3r} & 0.076 & 0.602 & 0.071 & 0.636 & 0.294 & 0.091 & 0.476 & 0.173 \\
\midrule
\multicolumn{9}{l}{\cellcolor{catgray}\textit{End-to-End Feed-Forward}} \\
Fast3R~\cite{yang2025fast3r} & 0.118 & 0.572 & 0.097 & 0.618 & 0.300 & 0.103 & 0.504 & 0.224 \\
FastVGGT~\cite{shen2025fastvggt} & 0.037 & 0.762 & 0.032 & 0.840 & 0.576 & \cellcolor{secondblue}\underline{0.039} & \cellcolor{secondblue}\underline{0.839} & \cellcolor{secondblue}\underline{0.479} \\
MapAnything~\cite{keetha2025mapanything} & 0.054 & 0.738 & 0.052 & 0.776 & 0.420 & \cellcolor{oomred}OOM & \cellcolor{oomred}OOM & \cellcolor{oomred}OOM \\
VGGT~\cite{wang2025vggt} & 0.034 & 0.849 & 0.029 & 0.883 & 0.661 & \cellcolor{oomred}OOM & \cellcolor{oomred}OOM & \cellcolor{oomred}OOM \\
WorldMirror~\cite{liu2025worldmirror} & 0.036 & 0.813 & 0.032 & 0.868 & 0.575 & \cellcolor{oomred}OOM & \cellcolor{oomred}OOM & \cellcolor{oomred}OOM \\
WorldMirror 2.0~\cite{hy2026hy} & 0.034 & 0.835 & 0.030 & 0.875 & 0.565 & \cellcolor{oomred}OOM & \cellcolor{oomred}OOM & \cellcolor{oomred}OOM \\
$\pi^{3}$~\cite{wang2025pi} & 0.031 & 0.842 & 0.026 & 0.890 & 0.649 & 0.052 & 0.538 & 0.332 \\
DA3-Giant~\cite{depthanything3} & \cellcolor{secondblue}\underline{0.027} & \cellcolor{secondblue}\underline{0.898} & \cellcolor{secondblue}\underline{0.024} & \cellcolor{bestblue}\textbf{0.929} & \cellcolor{bestblue}\textbf{0.742} & \cellcolor{oomred}OOM & \cellcolor{oomred}OOM & \cellcolor{oomred}OOM \\
VGGT-$\Omega$~\cite{vggtomega2026} & \cellcolor{secondblue}\underline{0.027} & \cellcolor{bestblue}\textbf{0.905} & \cellcolor{secondblue}\underline{0.024} & \cellcolor{secondblue}\underline{0.923} & 0.706 & \cellcolor{oomred}OOM & \cellcolor{oomred}OOM & \cellcolor{oomred}OOM \\
\midrule
\textbf{WorldMirror~3 (Ours)} & \cellcolor{bestblue}\textbf{0.025} & 0.893 & \cellcolor{bestblue}\textbf{0.022} & 0.918 & \cellcolor{secondblue}\underline{0.728} & \cellcolor{bestblue}\textbf{0.029} & \cellcolor{bestblue}\textbf{0.916} & \cellcolor{bestblue}\textbf{0.724} \\
\midrule
\gcell{VGGT~\cite{wang2025vggt} (\textit{CP/SP}, Multi-GPU)} & \gcell{--} & \gcell{--} & \gcell{--} & \gcell{--} & \gcell{--} & \gcell{0.041} & \gcell{0.823} & \gcell{0.522} \\
\gcell{VGGT-$\Omega$~\cite{vggtomega2026} (\textit{CP/SP}, Multi-GPU)} & \gcell{--} & \gcell{--} & \gcell{--} & \gcell{--} & \gcell{--} & \gcell{0.037} & \gcell{0.866} & \gcell{0.561} \\
\bottomrule
\end{tabular}%
}
\vspace{-2.5mm}
\end{table*}

\begin{table*}[p]
\centering
\caption{\textbf{Dynamic-scene comparison on SpatialBench across \emph{Sparse}, \emph{Medium}, and \emph{Dense} regimes.}
We report scene-weighted averages across all \emph{Dynamic} scenes ($72$ in \emph{Sparse}/\emph{Medium}; $79$ in \emph{Dense}, of which $68$ include depth ground truth and $11$ KITTI-Odometry sequences are pose-only; $\mathrm{F\text{-}Score}$ is omitted since dynamic sequences lack static multi-view 3D meshes).
We mark single-GPU \colorbox{bestblue}{\textbf{best}}, \colorbox{secondblue}{\underline{second-best}}, and out-of-memory (\colorbox{oomred}{OOM}); \gcell{gray} rows report multi-GPU \emph{CP/SP} \emph{Dense} baselines for accuracy reference.}
\label{tab:supp:dynamic}
\resizebox{0.91\textwidth}{!}{%
\renewcommand{\arraystretch}{1.01}
\setlength{\tabcolsep}{7.2pt}
\begin{tabular}{l cc ccc ccc}
\toprule
& \multicolumn{2}{c}{\textbf{Sparse}} & \multicolumn{3}{c}{\textbf{Medium}} & \multicolumn{3}{c}{\textbf{Dense}} \\
\cmidrule(lr){2-3} \cmidrule(lr){4-6} \cmidrule(lr){7-9}
\textbf{Method} & AbsRel$\downarrow$ & AUC@30$^{\circ}\uparrow$ & AbsRel$\downarrow$ & AUC@30$^{\circ}\uparrow$ & ATE$\downarrow$ & AbsRel$\downarrow$ & AUC@30$^{\circ}\uparrow$ & ATE$\downarrow$ \\
\midrule
\multicolumn{9}{l}{\cellcolor{catgray}\textit{Online, Streaming, and Test-Time Training}} \\
Spann3R~\cite{wang24spann3r} & 0.365 & 0.228 & 0.347 & 0.241 & 6.579 & 0.390 & 0.166 & 35.65 \\
CUT3R~\cite{wang2025continuous} & 0.295 & 0.415 & 0.278 & 0.329 & 3.977 & 0.330 & 0.155 & 34.39 \\
Stream3R~\cite{lan2025stream3r} & 0.178 & 0.474 & 0.322 & 0.222 & 10.842 & \cellcolor{oomred}OOM & \cellcolor{oomred}OOM & \cellcolor{oomred}OOM \\
StreamVGGT~\cite{zhuo2025streaming} & 0.227 & 0.478 & 0.252 & 0.413 & 7.962 & 0.251 & 0.314 & 36.56 \\
TTT3R~\cite{chen2025ttt3r} & 0.302 & 0.365 & 0.264 & 0.381 & 3.149 & 0.280 & 0.262 & 28.30 \\
\midrule
\multicolumn{9}{l}{\cellcolor{catgray}\textit{End-to-End Feed-Forward}} \\
Fast3R~\cite{yang2025fast3r} & 0.373 & 0.249 & 0.380 & 0.202 & 10.714 & 0.406 & 0.119 & 29.80 \\
FastVGGT~\cite{shen2025fastvggt} & 0.173 & 0.528 & 0.162 & 0.520 & 0.922 & 0.156 & 0.493 & 26.32 \\
MapAnything~\cite{keetha2025mapanything} & 0.232 & 0.453 & 0.220 & 0.424 & 2.757 & \cellcolor{oomred}OOM & \cellcolor{oomred}OOM & \cellcolor{oomred}OOM \\
VGGT~\cite{wang2025vggt} & 0.161 & 0.582 & 0.201 & 0.533 & 0.986 & \cellcolor{oomred}OOM & \cellcolor{oomred}OOM & \cellcolor{oomred}OOM \\
WorldMirror~\cite{liu2025worldmirror} & 0.221 & 0.540 & 0.186 & 0.520 & 1.848 & \cellcolor{oomred}OOM & \cellcolor{oomred}OOM & \cellcolor{oomred}OOM \\
WorldMirror 2.0~\cite{hy2026hy} & 0.194 & 0.600 & 0.158 & 0.563 & 1.768 & \cellcolor{oomred}OOM & \cellcolor{oomred}OOM & \cellcolor{oomred}OOM \\
$\pi^{3}$~\cite{wang2025pi} & 0.141 & 0.662 & 0.126 & 0.638 & 0.729 & \cellcolor{secondblue}\underline{0.134} & \cellcolor{secondblue}\underline{0.518} & \cellcolor{secondblue}\underline{22.06} \\
DA3-Giant~\cite{depthanything3} & 0.149 & 0.695 & 0.135 & 0.654 & 1.662 & \cellcolor{oomred}OOM & \cellcolor{oomred}OOM & \cellcolor{oomred}OOM \\
VGGT-$\Omega$~\cite{vggtomega2026} & \cellcolor{bestblue}\textbf{0.116} & \cellcolor{secondblue}\underline{0.723} & \cellcolor{secondblue}\underline{0.101} & \cellcolor{secondblue}\underline{0.693} & \cellcolor{secondblue}\underline{0.585} & \cellcolor{oomred}OOM & \cellcolor{oomred}OOM & \cellcolor{oomred}OOM \\
\midrule
\textbf{WorldMirror~3 (Ours)} & \cellcolor{secondblue}\underline{0.124} & \cellcolor{bestblue}\textbf{0.763} & \cellcolor{bestblue}\textbf{0.094} & \cellcolor{bestblue}\textbf{0.724} & \cellcolor{bestblue}\textbf{0.372} & \cellcolor{bestblue}\textbf{0.092} & \cellcolor{bestblue}\textbf{0.696} & \cellcolor{bestblue}\textbf{15.66} \\
\midrule
\gcell{VGGT~\cite{wang2025vggt} (\textit{CP/SP}, Multi-GPU)} & \gcell{--} & \gcell{--} & \gcell{--} & \gcell{--} & \gcell{--} & \gcell{0.205} & \gcell{0.482} & \gcell{27.20} \\
\gcell{VGGT-$\Omega$~\cite{vggtomega2026} (\textit{CP/SP}, Multi-GPU)} & \gcell{--} & \gcell{--} & \gcell{--} & \gcell{--} & \gcell{--} & \gcell{0.105} & \gcell{0.608} & \gcell{21.44} \\
\bottomrule
\end{tabular}%
}
\vspace{-2.5mm}
\end{table*}

\vspace{+0.5mm}
\noindent\textbf{Static-Scene Results.}
On static scenes (\cref{tab:supp:static}), WorldMirror~3 achieves the lowest $\mathrm{AbsRel}$ across all regimes ($0.025$ Sparse, $0.022$ Medium, $0.029$ Dense) and ranks second in Medium $\mathrm{F\text{-}Score}$ ($0.728$).
Its lead widens markedly in Dense: running on a single GPU, WorldMirror~3 tops all three metrics ($0.916$ $\mathrm{AUC}@30^{\circ}$, $0.724$ $\mathrm{F\text{-}Score}$), surpassing $8$-GPU VGGT-$\Omega$ and VGGT by $+5.0\text{--}9.3$ points in $\mathrm{AUC}@30^{\circ}$ and $+16.3\text{--}20.2$ points in $\mathrm{F\text{-}Score}$.

\vspace{+0.5mm}
\noindent\textbf{Dynamic-Scene Results.}
On dynamic scenes (\cref{tab:supp:dynamic}), moving foregrounds violate static epipolar geometry and sharply degrade global-attention baselines (\eg, VGGT drops from $0.883$ static to $0.533$ dynamic $\mathrm{AUC}@30^{\circ}$ in Medium).
WorldMirror~3 instead widens its margin, reducing Medium $\mathrm{ATE}$ by $36.4\%$ over VGGT-$\Omega$ ($0.585\to 0.372$) and leading in every single-GPU Dense metric.
This robustness stems from the Stage-2 distillation on $2.2\mathrm{M}$ real videos paired with deep 3D sparse windows that aggregate patches within coherent local neighborhoods rather than across moving distractors.

\section{Additional Qualitative Comparisons}
\label{sec:supp_qual}

\begin{figure*}[p]
  \centering
  \includegraphics[width=\textwidth]{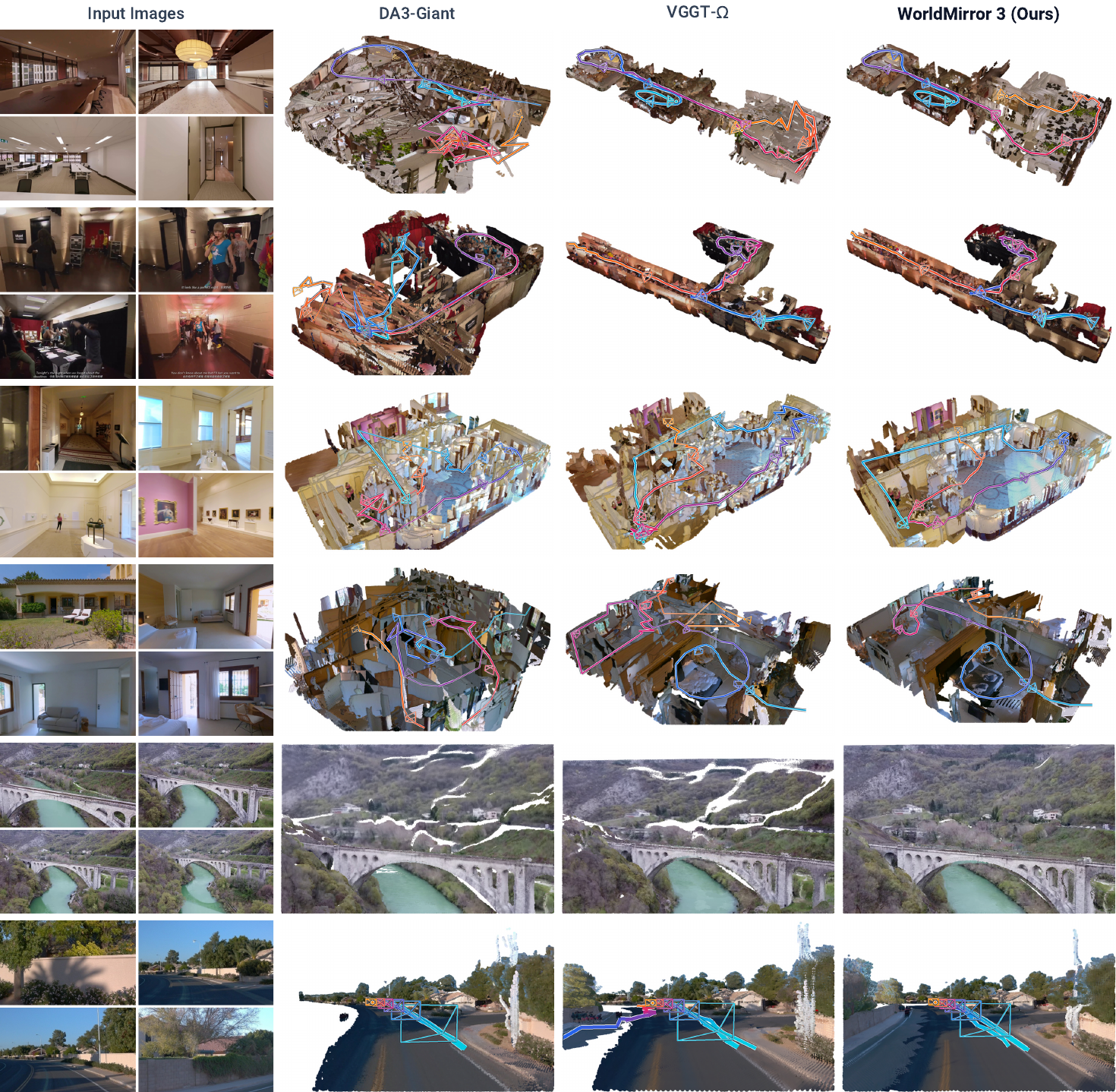}
  \vspace{-1.2em}
  \caption{\textbf{Additional qualitative comparisons} against DA3-Giant and VGGT-$\Omega$ without camera priors across indoor multi-room offices, L-shaped corridors, art galleries, and residences (top four rows), as well as an outdoor stone arch viaduct and a three-camera residential driving street with 3D camera trajectories (bottom two rows).}
  \label{fig:supp:qualitative}
\end{figure*}

\noindent\textbf{Indoor Multi-Room Walkthroughs.}
Complementing \cref{sec:exp:qualitative} in the main paper, \cref{fig:supp:qualitative} (top four rows) compares uncalibrated reconstructions against DA3-Giant~\cite{depthanything3} and VGGT-$\Omega$~\cite{vggtomega2026} across multi-room offices, L-shaped corridors, art galleries, and residences.
DA3-Giant warps or fragments geometry across room transitions and VGGT-$\Omega$ loses distal rooms or accumulates floaters, whereas WorldMirror~3 recovers complete floorplans with crisp walls and coherent trajectories.

\vspace{+0.5mm}
\noindent\textbf{Outdoor Bridge and Multi-Camera Street Scenes.}
\Cref{fig:supp:qualitative} (bottom two rows) extends the comparison to a large-span stone viaduct over a river gorge and a three-camera residential driving sequence.
On the viaduct, DA3-Giant and VGGT-$\Omega$ leave missing chunks along the rear mountainside and bridge arches.
On the multi-camera street, DA3-Giant fails to register the side-looking stream (missing the left wall) while VGGT-$\Omega$ produces split, drifting trajectories and surface holes. In contrast, WorldMirror~3 recovers the full viaduct, valley terrain, and smoothly co-registers multi-camera trajectories.

\clearpage

\end{document}